\documentclass[letterpaper]{article} 
\usepackage{aaai2027}  
\usepackage[hyphens]{url}  
\usepackage{graphicx} 
\usepackage{natbib}  
\usepackage{caption} 
\usepackage{algorithm}
\usepackage{algorithmic}

\usepackage{newfloat}
\usepackage{listings}
\DeclareCaptionStyle{ruled}{labelfont=normalfont,labelsep=colon,strut=off} 
\floatstyle{ruled}
\newfloat{listing}{tb}{lst}{}
\floatname{listing}{Listing}

\usepackage{booktabs}

\title{DIGE: Granularity-Decoupled On-Policy Distillation for Reasoning Tasks}
\author{
    Rongchuan Mu\textsuperscript{\rm 1}\equalcontrib,
    Zexin Wang\textsuperscript{\rm 1}\equalcontrib,
    Qianyu Wang\textsuperscript{\rm 1}\equalcontrib,
    Jiafeng Liang\textsuperscript{\rm 1},
    Haoyuan Xu\textsuperscript{\rm 1},\\
    Zhenyu Hu\textsuperscript{\rm 1},
    Zhihao Zhu\textsuperscript{\rm 1},
    Yaqi Li\textsuperscript{\rm 1},
    Chenxing Li\textsuperscript{\rm 4},
    Liqun Liu\textsuperscript{\rm 1},
    Ming Liu\textsuperscript{\rm 1,2,3}\corresponding
}
\affiliations{
    \textsuperscript{\rm 1}Harbin Institute of Technology, Harbin, China\\
    \textsuperscript{\rm 2}Pengcheng Laboratory, Shenzhen, China\\
    \textsuperscript{\rm 3}SuZhou Institute for Advanced Research, Harbin Institute of Technology\\
    \textsuperscript{\rm 4}Tsinghua University\\
    \{rcmu,zxwang,qywang\}@ir.hit.edu.cn
}

\usepackage{amsmath}
\usepackage{amssymb}
\usepackage{amsthm}
\newtheorem{proposition}{Proposition}
\usepackage[table]{xcolor}
\usepackage{soul}
\usepackage{multirow}
\usepackage{array}
\usepackage{tcolorbox}
\usepackage{placeins}
\usepackage{tabularx}
\tcbuselibrary{breakable}
\usepackage{capt-of}

\definecolor{groupgray}{gray}{0.90}
\definecolor{stageblue}{RGB}{214,242,250}

\definecolor{lightcyan}{rgb}{0.88, 1.0, 1.0}
\definecolor{ourblue}{RGB}{200, 240, 255}
\definecolor{lightgrayheader}{gray}{0.9}
\definecolor{headerblue}{RGB}{103, 153, 204} 
\definecolor{bodyblue}{RGB}{235, 245, 255}   

\newcommand{\DIGEArxivFull}{}

\begin{document}

\maketitle

\begin{abstract}

On-policy distillation (OPD) mitigates exposure bias by training on student-generated rollouts while providing dense token-level teacher supervision. However, because the teacher signal is conditioned on student prefixes, it remains local and provides limited guidance on how intermediate decisions affect the final answer. Existing privileged OPD methods introduce additional information during training but typically conflate heterogeneous signals and optimize them at the same granularity. We propose \textbf{DIGE}, a granularity-decoupled on-policy post-training framework for reasoning tasks, consisting of two stages. In Stage I, DIGE uses the ground-truth answer as privileged information and decomposes the privileged distillation signal into an imitation signal and an information signal. The former captures the distributional discrepancy between the student and teacher, whereas the latter measures how each token changes the teacher's belief in the ground-truth answer. DIGE optimizes the imitation signal at the token level and the information signal at the reasoning-step level. It further uses discounted future-information returns to assign credit from later reasoning steps to earlier ones. Stage II removes the teacher and continues self-improvement through reinforcement learning with verifiable rewards (RLVR). Across nine benchmarks, DIGE achieves the highest average performance among all evaluated post-training baselines for both model sizes, improving the initial 4B and 8B models by \textbf{24.33} and \textbf{21.77} percentage points, respectively. The resulting non-thinking models attain comparable performance to their thinking-mode counterparts.
\end{abstract}

\section{Introduction}

On-policy distillation (OPD) has become a common post-training paradigm across domains~\citep{agarwal2024policy, yang2025qwen3, zeng2026glm, xiao2026mimo, li2026video, zhong2026vla}. By supervising the student on its own generated rollouts, OPD mitigates the exposure bias of conventional knowledge distillation~\citep{agarwal2024policy,rao2026exploring}. Whereas RLVR methods such as GRPO~\citep{shao2024deepseekmath} and DAPO~\citep{yu2026dapo} typically learn from sparse outcome rewards, OPD provides dense token-level teacher supervision without requiring process-level reward annotations. However, its supervision is autoregressively generated by the teacher conditioned on student-produced prefixes. Consequently, the signal at each position mainly evaluates whether the current token is a plausible continuation, providing limited guidance about its contribution to the final answer. This local, prefix-conditioned supervision is sensitive to both student-prefix quality and teacher--student reasoning-style mismatch~\citep{li2026rethinking,zhu2026many}.

\begin{figure}[t]
    \centering
    \includegraphics[width=\columnwidth]{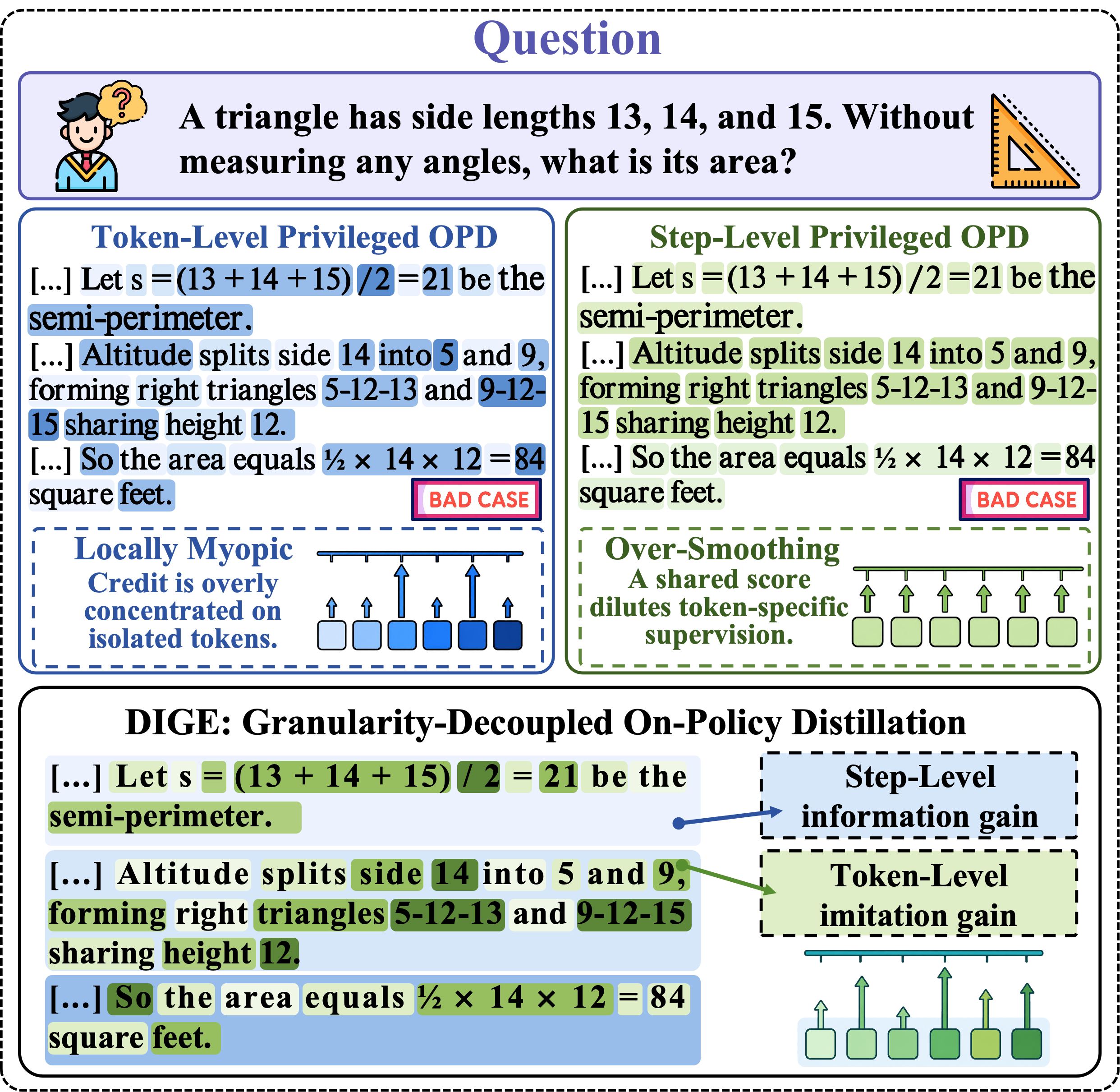}
    \caption{The granularity dilemma in privileged OPD. Token-level
optimization preserves fine-grained imitation but localizes information credit to isolated answer-correlated tokens, whereas step-level
aggregation preserves semantic units but dilutes token-specific imitation across scaffolding tokens. DIGE optimizes the imitation signal at the token level and the information signal at the step level.}
    \label{fig:dlm}
\end{figure}

Inspired by on-policy self-distillation~\citep{hubotter2026reinforcement,
zhao2026self}, recent studies condition the teacher on training-time
privileged information and distill the induced behavior through
on-policy distribution alignment~\citep{penaloza2026privileged,ye2026policy}. Unlike
self-distillation, we study an  asymmetric teacher-student setting in
which only the external teacher accesses such information. Despite
providing guidance beyond local prefix continuation, existing methods
face \textbf{three limitations}. First, optimizing heterogeneous teacher signals at a shared granularity creates a dilemma (Figure~\ref{fig:dlm}). Existing token-level optimization may concentrate answer oriented credit on isolated tokens, undercrediting the supporting tokens within the same reasoning unit and potentially exacerbating privileged-information-induced shortcuts at inference time~\citep{zhang2026beyond}. A natural step-level alternative, however, would oversmooth dense imitation by diluting token-specific discrepancies across scaffolding tokens, hindering effective teacher imitation and degrading performance. Second, due to the unidirectional nature of autoregressive generation, teacher supervision provides no direct mechanism for assigning downstream information credit from later reasoning states to earlier states. Third, a fixed teacher provides distribution-alignment supervision rather than directly optimizing answer correctness, and its marginal benefit may diminish as the student becomes increasingly aligned with it. This motivates a complementary teacher-free objective based on verifier feedback.

To address these limitations, we propose \textbf{DIGE}, a granularity-decoupled on-policy post-training framework for reasoning tasks, consisting of two stages. In Stage I, DIGE uses the ground-truth answer as training-time privileged information and decomposes privileged distillation into two complementary signals: an \textbf{imitation signal} that measures the student-teacher distributional discrepancy and an \textbf{information signal} defined by the privileged-versus-unprivileged teacher contrast. Under ideal answer conditioning, the raw information statistic is equivalent to the token-induced change in the teacher's log belief in the ground-truth answer and can be estimated with only one additional teacher forward pass per rollout. This decomposition allows the two signals to be optimized at granularities suited to their distinct roles.

Stage I optimizes the imitation signal at the token level to preserve dense teacher guidance, while aggregating the information signal at the reasoning-step level for semantically coherent credit assignment. 
It further uses discounted future information returns to assign downstream temporal credit to earlier steps. Stage II then removes teacher supervision and continues training through RLVR, providing a complementary correctness-oriented objective. Across nine reasoning benchmarks, Stage I improves average performance over the original non-thinking models by \textbf{21.02} and \textbf{19.69} percentage points for Qwen3-4B and Qwen3-8B, respectively; Stage II further increases these gains to \textbf{24.33} and \textbf{21.77}, achieving performance comparable to their thinking-mode counterparts. At both stages, DIGE achieves the highest average performance among the evaluated post-training baselines for both model sizes.

Overall, our contributions are summarized as follows:
\begin{itemize}
    \item We decompose heterogeneous privileged distillation signal into an \emph{imitation signal} and an \emph{information signal}. Under ideal answer conditioning, the raw information statistic admits a belief-increment interpretation, providing a clearer view of the optimization objective.
    \item  We propose \textbf{DIGE}: Stage I combines token-level imitation with reasoning-step-level information optimization and discounted downstream temporal credit, while Stage II enables continued self-improvement through verifier-based reinforcement learning.
    \item  Across nine reasoning benchmarks, DIGE achieves the highest average performance among representative distillation and RL methods for both 4B and 8B non-thinking students, with aggregate results comparable to those of their thinking-mode counterparts.
\end{itemize}

\section{Preliminaries}

\subsection{On-Policy Distillation and Policy Optimization}
\label{sec:on-policy distillation and rl}

Let $x\sim\mathcal{D}$ denote a prompt, $\pi_T$ the teacher policy, and $\pi_\theta$ the student policy. Before each rollout phase, we set
$\pi_{\theta_{\mathrm{old}}}\leftarrow\pi_\theta$
and sample $y\sim\pi_{\theta_{\mathrm{old}}}(\cdot\mid x)$. We write $c_t=(x,y_{<t})$ for the context at token $t$. OPD evaluates student rollouts with the teacher, thereby providing dense token-level supervision~\citep{agarwal2024policy,li2026rethinking}. Following prior work, we use the reverse KL divergence, whose Monte Carlo estimator yields the imitation reward
\begin{equation}
r_t^{\mathrm{im}}
=
\operatorname{sg}\!\left[
\log\frac{\pi_T(y_t\mid c_t)}
{\pi_{\theta_{\mathrm{old}}}(y_t\mid c_t)}
\right],
\label{eq:imitation_reward}
\end{equation}
where $\operatorname{sg}$ denotes the stop-gradient operation. For a context $c_t$, $r_t^{\mathrm{im}}$ is a single-sample Monte Carlo estimator of the negative reverse KL divergence, whose expectation satisfies
\[
\mathbb{E}_{y_t\sim\pi_{\theta_{\mathrm{old}}}(\cdot\mid c_t)}
\left[r_t^{\mathrm{im}}\right]
=
-D_{\mathrm{KL}}\!\left(
\pi_{\theta_{\mathrm{old}}}(\cdot\mid c_t)
\Vert
\pi_T(\cdot\mid c_t)
\right).
\]
Maximizing its expectation is equivalent to minimizing the reverse KL divergence from the student to the teacher~\citep{gu2024minillm,jin2026entropy,xing2026trust}.

Following the policy-gradient view of OPD~\citep{yang2026learning,oh2026kl}, we treat $r_t^{\mathrm{im}}$ as a token-level advantage. For a general advantage estimate $\hat{A}_t$, we optimize the student using the token-averaged DAPO objective with asymmetric clipping~\citep{schulman2017proximal,yu2026dapo}:
\begin{align}
\mathcal{L}_{\mathrm{DAPO}}(\theta)
= -\mathbb{E}_{t}\Bigl[
\min\Bigl(
&\rho_t\hat{A}_t,
\label{eq:dapo}\\
&\operatorname{clip}\!\left(
\rho_t,
1-\epsilon_{\mathrm{low}},
1+\epsilon_{\mathrm{high}}
\right)\hat{A}_t
\Bigr)
\Bigr].
\notag
\end{align}
where
$\rho_t=\pi_\theta(y_t\mid c_t)/
\pi_{\theta_{\mathrm{old}}}(y_t\mid c_t)$,
and $\mathbb{E}_t$ averages over all sampled tokens. We adopt DAPO's token-level loss and asymmetric clipping but not its dynamic sampling strategy.

\subsection{On-Policy Distillation with Privileged Information}

Privileged OPD additionally conditions the teacher on training-time information $h$ while keeping it hidden from the student. Its token-level reward is
\begin{equation}
r_t^{\mathrm{hint}}
=
\operatorname{sg}\!\left[
\log\frac{\pi_T(y_t\mid c_t,h)}
{\pi_{\theta_{\mathrm{old}}}(y_t\mid c_t)}
\right].
\label{eq:hint}
\end{equation}
Using $r_t^{\mathrm{hint}}$ as $\hat{A}_t$ in Eq.~\ref{eq:dapo} yields the token-level privileged-OPD update considered in this work. We study a heterogeneous external-teacher setting without parameter sharing between the teacher and student, where both a teacher-student imitation discrepancy and an incremental privileged signal are present. Under parameter-sharing self-distillation, the imitation term either vanishes for identical policies or measures discrepancy across model snapshots, yielding an objective distinct from our formulation.
\section{Method}
\begin{figure*}[t]
    \centering
    \includegraphics[width=\linewidth]{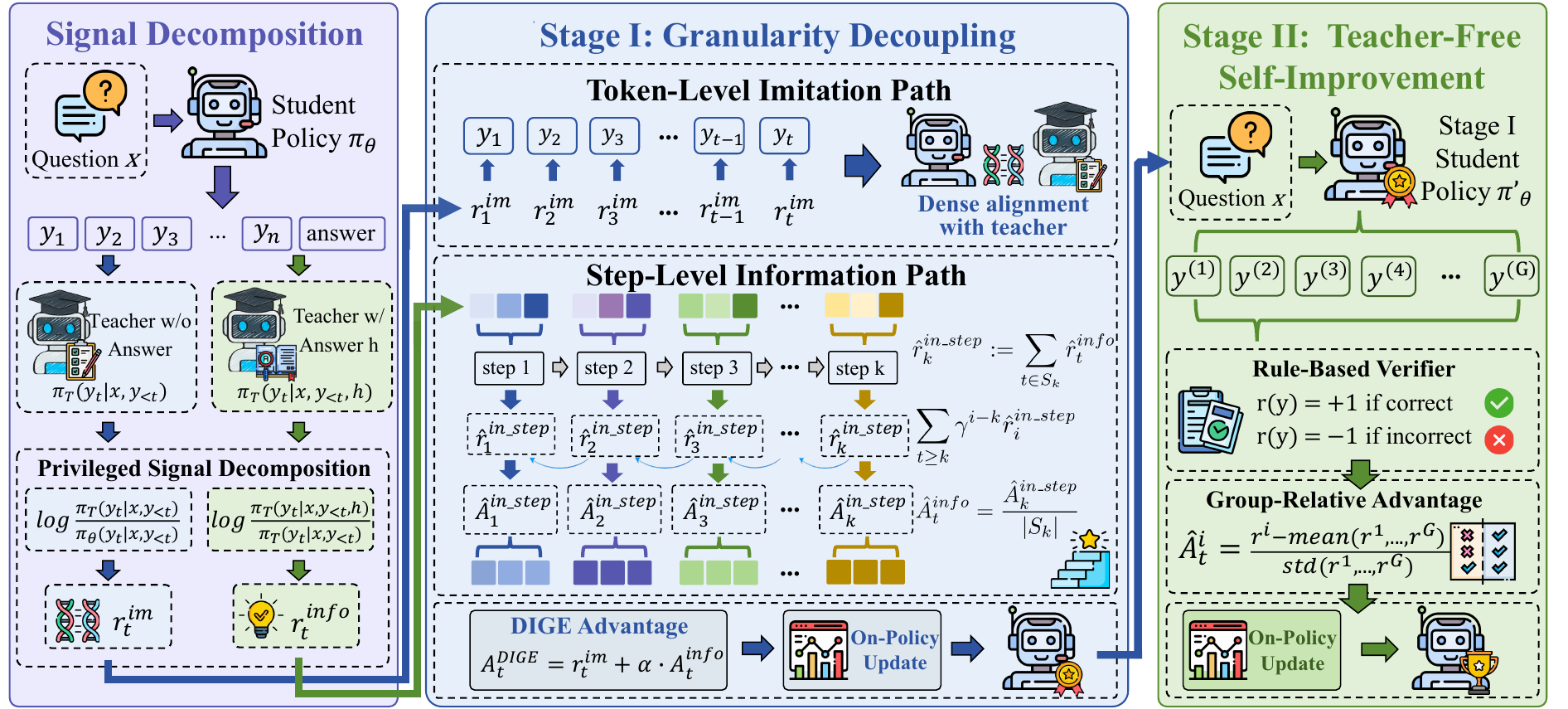}
    \caption{Overview of DIGE. \textbf{Left:} Privileged teacher supervision is decomposed into an imitation signal that captures the student-teacher distributional discrepancy and an information signal that measures the change in the teacher's answer belief associated with each token. \textbf{Middle:} Stage I optimizes imitation at the token level and information at the reasoning-step level, with future information gains propagated backward to earlier steps. \textbf{Right:} Stage II removes the teacher and continues self-improvement through verifier-guided on-policy exploration.}
    \label{fig:main}
\end{figure*}

Figure~\ref{fig:main} provides an overview of DIGE. We first decompose privileged OPD into two supervision signals (Section~\ref{sec:decompose}). We then introduce Stage I, which performs granularity-decoupled optimization with discounted future-information credit (Section~\ref{sec:granularity}), followed by Stage II, which removes teacher supervision and further improves the student through teacher-free RLVR (Section~\ref{sec:teacher-free}).

\subsection{Decomposing Privileged Distillation Signals}  \label{sec:decompose}
We begin by decomposing the privileged distillation reward in Eq.~\ref{eq:hint}. By adding and subtracting the teacher log-probability without privileged information, the reward can be rewritten as follows:
\begin{equation}
\label{eq:seperate}
\begin{aligned}
r_t^{\text{hint}}
&= \log \pi_T(y_t \mid x,y_{<t},h)
 - \log {\pi_{\theta_{\mathrm{old}}}(y_t\mid c_t)} \\
&= \log \pi_T(y_t \mid x,y_{<t},h)
 - \log \pi_T(y_t \mid x,y_{<t}) \\
&\quad
 + \log \pi_T(y_t \mid x,y_{<t})
 - \log {\pi_{\theta_{\mathrm{old}}}(y_t\mid c_t)} \\
&=
\underbrace{
\log
\frac{\pi_T(y_t \mid x,y_{<t})}
{{\pi_{\theta_{\mathrm{old}}}(y_t\mid c_t)}}
}_{r_t^{\text{im}}}
+
\underbrace{
\log
\frac{\pi_T(y_t \mid x,y_{<t},h)}
{\pi_T(y_t \mid x,y_{<t})}
}_{r_t^{\text{info}}}.
\end{aligned}
\end{equation}
The first term, $r_t^{\text{im}}$, is an imitation signal that measures the sampled discrepancy between the external teacher and the behavior policy. The second term, $r_t^{\text{info}}$, is an information signal that measures how much the privileged information changes the teacher's belief about the current token. In this work, we instantiate the privileged information as the ground-truth answer $a^\star$. Under ideal answer conditioning, $r_t^{\mathrm{info}}$ admits the following answer-oriented interpretation.
\begin{proposition}
\label{prop:belief_increment}
Let \(A\) denote the answer variable under the teacher distribution.
Under the ideal answer-conditioned setting in which the privileged
teacher distribution corresponds to conditioning on \(A=a^\star\),
the information signal satisfies
\[
r_t^{\mathrm{info}}
=
\log \pi_T(A=a^\star \mid x,y_{\leq t})
-
\log \pi_T(A=a^\star \mid x,y_{<t}).
\]
Thus, \(r_t^{\mathrm{info}}\) represents the increment in the teacher's
log-probability assigned to the ground-truth answer after conditioning
on token \(y_t\).
\end{proposition}
The proof is in Appendix A. The proposition shows that tokens that increase the teacher's belief in the correct answer receive positive information signals, whereas tokens that leave this belief unchanged receive near-zero signals and those that decrease it receive negative signals. This requires only one additional teacher forward pass per rollout. In practice, we provide $a^\star$ through an in-context template $h(a^\star)$, which instantiates a computable privileged-teacher proxy rather than exact access to the ideal conditional distribution. The template of $h(a^\star)$ is in Appendix C.

\subsection{Granularity-Decoupled Optimization with Future-Information Credit} \label{sec:granularity}
Assigning the contribution of each token to the final answer is a credit assignment problem. Since answer-oriented credit is often associated with temporally extended semantic units rather than isolated tokens, optimizing per-token information signals can produce noisy training signals that are weakly correlated with correctness~\citep{sutton1999between}. Motivated by this, DIGE treats each reasoning step as a temporally extended unit, which preserves more complete semantic information during optimization.


DIGE only requires an ordered segmentation operator $\operatorname{Seg}(y)$ that partitions a rollout into contiguous, non-overlapping spans, without depending on a specific segmentation method. In practice, we prompt the student to produce step-separated solutions and instantiate $\operatorname{Seg}(y)$ using double-newline separators (\texttt{\textbackslash n\textbackslash n}). The prompt is provided in Appendix C. Double newlines commonly serve as lightweight boundaries in step-structured reasoning traces~\citep{yang2025qwen3,zeng2026glm,chen2026minimax,team2026kimi,xu2026deepseek}. This design avoids external segmentation models and their potential text distortion or segmentation errors~\citep{belkhiter2025step}. Similar lightweight constructions have also proven effective and robust in reasoning supervision~\citep{lightman2024let}. We regard the resulting formatting-defined spans as proxies for semantic reasoning steps rather than assuming perfect semantic segmentation. A response without separators forms one candidate span; spans shorter than $\mathcal{L}$ tokens are excluded from the information branch~\citep{cao2025step}, while their tokens remain in the policy loss and retain imitation supervision.

Let a rollout be divided into $N$ reasoning steps, where the $k$-th step is denoted by $S_k=\{b_k,\ldots,e_k\}$. We aggregate the token-level information signals within each step to obtain a step-level information gain:
\begin{equation}
\hat{r}_k^{\text{info-step}}
:=
\sum_{t\in S_k} r_t^{\text{info}}.
\end{equation}
Under the ideal answer-conditioned setting of Proposition~\ref{prop:belief_increment}, the chain rule for pointwise mutual information gives
\begin{equation}
\hat{r}_k^{\text{info-step}}
=
\operatorname{PMI}
\left(
y_{S_k};a^\star
\mid x,y_{<b_k}
\right).
\end{equation}
To assign sampled downstream temporal credit to earlier decisions under the observed rollout, we compute a discounted future-information return for each step:
\begin{equation}
\hat{R}_k^{\text{info}}
=
\sum_{i=k}^{N}
\gamma^{i-k}
\hat{r}_i^{\text{info-step}},
\label{eq:telescope}
\end{equation}
where $\gamma\in[0,1]$ controls the temporal credit horizon. When $\gamma=0$, only the current step signal is retained; when $\gamma>0$, later information signals contribute discounted credit to earlier steps. This construction is an on-policy reward-to-go estimator, not a counterfactual estimate of causal contribution. Inspired by GRPO~\citep{shao2024deepseekmath}, we apply within-trajectory standardization to compare step returns under a shared rollout context and stabilize their scale across problems. This is a trajectory-conditioned relative credit rule rather than a learned state-value baseline. The trajectory mean $\mu$ and standard deviation $\sigma$ are
\begin{equation}
\mu=\frac{1}{N}\sum_{j=1}^{N}\hat{R}_j^{\mathrm{info}},\quad \sigma=\sqrt{\frac{1}{N}\sum_{j=1}^{N}(\hat{R}_j^{\mathrm{info}}-\mu)^2}.
\end{equation}
The information-gain advantage of step $S_k$ is then
\begin{equation}
\hat{A}_k^{\text{info-step}}
=
\frac{
\hat{R}_k^{\text{info}}-\mu
}{
\sigma+\epsilon
},
\end{equation}
where $\epsilon>0$ ensures numerical stability. When $\sigma>0$, this positive affine transformation preserves the within-trajectory ordering of step returns. A negative advantage therefore indicates a return below the current rollout average, not necessarily negative raw information gain. When $N=1$ or $\sigma=0$, we set the information advantage to zero. We distribute this step-level advantage to its tokens with length normalization:
\begin{equation}
\hat{A}_t^{\text{info}}
=
\frac{
\hat{A}_k^{\text{info-step}}
}{
|S_k|
},
\qquad t\in S_k.
\end{equation}
We combine the token-level imitation signal and the step-level information signal with a weighting coefficient $\alpha$, yielding the DIGE training signal:
\begin{equation}
\hat{A}_t^{\text{DIGE}} = r_t^{\text{im}} + \alpha \cdot \hat{A}_t^{\text{info}}.
\label{eq:total_sum}
\end{equation}
The student is then updated with the same surrogate objective as in Eq.~\ref{eq:dapo}, using $\hat{A}_t^{\text{DIGE}}$ as the token-level advantage.

\subsection{Teacher-Free On-Policy Self-Improvement} \label{sec:teacher-free}
Since the teacher remains fixed during training, the marginal benefit of teacher supervision may diminish as the student becomes increasingly aligned with the teacher, eventually limiting further improvement through distillation alone. Meanwhile, verifier-based RLVR directly optimizes final-answer correctness and provides supervision complementary to dense teacher guidance. DIGE therefore adopts a two-stage strategy. After completing Stage I training, Stage II removes the teacher and switches to verifier-based self-exploration.

In Stage II, a rule-based verifier $\mathcal{R}$ assigns an outcome reward to each student response $y$:
\begin{equation}
r(y) =
\begin{cases}
1,  & \text{if } y \text{ is correct}, \\
-1, & \text{if } y \text{ is incorrect}.
\end{cases}
\end{equation}
Given a group of responses sampled for the same prompt, DIGE follows GRPO to compute group-relative advantages from their outcome rewards~\citep{shao2024deepseekmath}. The resulting sequence-level advantage is broadcast to every token in the corresponding response, and the student is optimized using the same surrogate objective as in Eq.~\ref{eq:dapo}. This preserves a consistent optimization form across both stages while shifting the supervision from teacher-derived signals to verifier-based outcome feedback, enabling continued on-policy exploration after teacher-guided distillation plateaus.
\section{Experiment}
\ifdefined\DIGEArxivFull
\begin{table*}[t]
\centering
{\small
\setlength{\tabcolsep}{2.0pt}
\renewcommand{\arraystretch}{1.05}
\begin{tabular}{@{}
>{\raggedright\arraybackslash}p{0.205\textwidth}
*{10}{>{\centering\arraybackslash}p{0.066\textwidth}}
@{}}
\toprule
\multirow{2}{*}{\textbf{Model}}
& \textbf{AIME24}
& \textbf{AIME25}
& \textbf{AIME26}
& \textbf{AMC23}
& \textbf{GPQA.}
& \textbf{HMMT.}
& \textbf{MATH.}
& \textbf{MMLU.}
& \textbf{LCB.}
& \multirow{2}{*}{\textbf{Avg.}} \\
\cmidrule(lr){2-2}
\cmidrule(lr){3-3}
\cmidrule(lr){4-4}
\cmidrule(lr){5-5}
\cmidrule(lr){6-6}
\cmidrule(lr){7-7}
\cmidrule(lr){8-8}
\cmidrule(lr){9-9}
\cmidrule(lr){10-10}
& \textbf{Avg@16}
& \textbf{Avg@16}
& \textbf{Avg@16}
& \textbf{Avg@16}
& \textbf{Avg@4}
& \textbf{Avg@16}
& \textbf{Pass@1}
& \textbf{Pass@1}
& \textbf{Pass@1}
& \\
\midrule

\multicolumn{11}{@{}l}{\textbf{\textit{Reasoning Baseline Models}}} \\
Qwen3-4B (thinking)
& 63.54 & 51.25 & 55.21 & 89.38 & 49.87 & 34.17 & 94.60 & 67.17 & 65.78 & 63.44 \\
Qwen3-8B (thinking)
& 64.38 & 52.08 & 56.04 & 89.84 & 56.82 & 32.50 & 95.40 & 73.69 & 65.40 & 65.13 \\
\midrule

\multicolumn{11}{@{}l}{\textbf{\textit{External Teacher Model}}} \\
Qwen3-30B-A3B-Ins.-2507
& 74.17 & 61.88 & 76.25 & 96.88 & 60.35 & 42.92 & 97.00 & 76.96 & 58.77 & 71.69 \\
\midrule

\multicolumn{11}{@{}l}{\textbf{\textit{Qwen3-4B (no thinking)}}} \\

Original Model
& 21.88 & 21.25 & 18.12 & 60.62 & 41.04 & 10.00 & 84.00 & 59.77 & 36.78 & 39.27 \\
GRPO
& \underline{58.13} & 50.62 & 50.42 & 90.62 & 45.96 & 29.38 & 93.80 & 61.14 & 40.28 & 57.82 \\
OPD
& 53.54 & 49.58 & 51.25 & 88.75 & \underline{50.00} & 29.17 & 92.60 & 66.03 & 37.54 & 57.61 \\
G-OPD
& 54.79 & 48.96 & 52.29 & 85.00 & 48.74 & 31.25 & 93.20 & \underline{66.83} & \underline{49.05} & 58.90 \\
OPCD
& 56.46 & 47.50 & 52.29 & 90.00 & 47.98 & 29.79 & 93.00 & 65.76 & 45.12 & 58.66 \\
EOPD
& 53.75 & 46.88 & 52.08 & \underline{91.87} & 45.45 & 28.75 & 92.60 & 66.31 & 48.06 & 58.42 \\
Uni-OPD
& 56.46 & 47.92 & 47.50 & 90.62 & 48.23 & 29.79 & \underline{94.20} & 65.38 & 44.93 & 58.34 \\
SCOPE
& 54.58 & 48.33 & 51.25 & 88.12 & \textbf{50.25} & 27.08 & 93.60 & 65.73 & 47.39 & 58.48 \\
DIGE-Stage I
& 57.92 & \underline{50.83} & \underline{54.58} & \underline{91.87} & 48.36 & \underline{32.29} & 94.00 & 66.73 & 46.07 & \underline{60.29} \\
DIGE-Stage II
& \textbf{63.96} & \textbf{55.42} & \textbf{60.83} & \textbf{93.75} & 48.61 & \textbf{34.58} & \textbf{95.20} & \textbf{67.22} & \textbf{52.80} & \textbf{63.60} \\

\midrule

\multicolumn{11}{@{}l}{\textbf{\textit{Qwen3-8B (no thinking)}}} \\

Original Model
& 29.17 & 22.92 & 17.29 & 66.87 & 43.43 & 14.58 & 85.00 & 63.60 & 37.35 & 42.25 \\
GRPO
& 47.92 & 35.83 & 38.33 & 81.87 & 48.36 & 20.62 & 93.00 & 66.01 & 38.20 & 52.24 \\
OPD
& 59.58 & 48.13 & 54.37 & \underline{93.75} & 51.14 & 26.04 & 94.00 & 69.64 & 47.30 & 60.44 \\
G-OPD
& 57.29 & 49.38 & 56.88 & 90.62 & 53.28 & 25.83 & 93.80 & \textbf{71.44} & \textbf{51.21} & 61.08 \\
OPCD
& 62.29 & 48.33 & 54.17 & 91.25 & \underline{53.41} & 27.71 & \textbf{96.00} & 69.84 & 46.73 & 61.08 \\
EOPD
& 57.50 & 46.46 & 54.58 & 91.25 & \textbf{53.79} & 26.88 & 93.80 & \underline{71.19} & \underline{49.67} & 60.57 \\
Uni-OPD
& 60.83 & 49.58 & 54.37 & 92.50 & 51.01 & 26.46 & 93.80 & 69.61 & 46.26 & 60.49 \\
SCOPE
& 58.96 & 48.33 & 52.71 & \textbf{94.38} & 53.03 & 25.21 & \underline{94.40} & 69.53 & 46.07 & 60.29 \\
DIGE-Stage I
& \underline{62.71} & \underline{50.63} & \underline{57.29} & 93.13 & 52.40 & \underline{29.17} & \underline{94.40} & 70.04 & 47.77 & \underline{61.94} \\
DIGE-Stage II
& \textbf{64.58} & \textbf{56.46} & \textbf{59.79} & \underline{93.75} & 53.28 & \textbf{31.46} & \textbf{96.00} & \underline{71.19} & \underline{49.67} & \textbf{64.02} \\

\bottomrule
\end{tabular}
}
\caption{Main results (\%) on reasoning benchmarks. Qwen3-30B-A3B-Ins.-2507: Qwen3-30B-A3B-Instruct-2507; GPQA.: GPQA-Diamond; MATH.: MATH-500; HMMT.: HMMT25-Feb; MMLU.: MMLU-Pro; LCB.: LiveCodeBench v6. For benchmarks with relatively few test instances, we report Avg@16 or Avg@4 to reduce evaluation variance caused by the small sample size. All post-trained student models are evaluated in non-thinking mode, and no privileged information is used during inference. We set the maximum output length to 16,384 tokens. Best/2nd within each model
size are \textbf{bolded}/\underline{underlined}.}
\label{tab:main_results}
\end{table*}
\else
\begin{table*}[t]
\centering
{\small
\setlength{\tabcolsep}{2.0pt}
\renewcommand{\arraystretch}{1.05}
\begin{tabular}{@{}
>{\raggedright\arraybackslash}p{0.205\textwidth}
*{10}{>{\centering\arraybackslash}p{0.066\textwidth}}
@{}}
\toprule
\multirow{2}{*}{\textbf{Model}}
& \textbf{AIME24}
& \textbf{AIME25}
& \textbf{AIME26}
& \textbf{AMC23}
& \textbf{GPQA.}
& \textbf{HMMT.}
& \textbf{MATH.}
& \textbf{MMLU.}
& \textbf{LCB.}
& \multirow{2}{*}{\textbf{Avg.}} \\
\cmidrule(lr){2-2}
\cmidrule(lr){3-3}
\cmidrule(lr){4-4}
\cmidrule(lr){5-5}
\cmidrule(lr){6-6}
\cmidrule(lr){7-7}
\cmidrule(lr){8-8}
\cmidrule(lr){9-9}
\cmidrule(lr){10-10}
& \textbf{Avg@16}
& \textbf{Avg@16}
& \textbf{Avg@16}
& \textbf{Avg@16}
& \textbf{Avg@4}
& \textbf{Avg@16}
& \textbf{Pass@1}
& \textbf{Pass@1}
& \textbf{Pass@1}
& \\
\midrule

\multicolumn{11}{@{}l}{\textbf{\textit{Reasoning Baseline Models}}} \\
Qwen3-4B (thinking)
& 63.54 & 51.25 & 55.21 & 89.38 & 49.87 & 34.17 & 94.60 & 67.17 & 65.78 & 63.44 \\
Qwen3-8B (thinking)
& 64.38 & 52.08 & 56.04 & 89.84 & 56.82 & 32.50 & 95.40 & 73.69 & 65.40 & 65.13 \\
\midrule

\multicolumn{11}{@{}l}{\textbf{\textit{External Teacher Model}}} \\
Qwen3-30B-A3B-Ins.-2507
& 74.17 & 61.88 & 76.25 & 96.88 & 60.35 & 42.92 & 97.00 & 76.96 & 58.77 & 71.69 \\
\midrule

\multicolumn{11}{@{}l}{\textbf{\textit{Qwen3-4B (no thinking)}}} \\

Original Model
& 21.88 & 21.25 & 18.12 & 60.62 & 41.04 & 10.00 & 84.00 & 59.77 & 36.78 & 39.27 \\
GRPO
& \underline{58.13} & 50.62 & 50.42 & 90.62 & 45.96 & 29.38 & 93.80 & 61.14 & 40.28 & 57.82 \\
OPD
& 53.54 & 49.58 & 51.25 & 88.75 & \underline{50.00} & 29.17 & 92.60 & 66.03 & 37.54 & 57.61 \\
G-OPD
& 54.79 & 48.96 & 52.29 & 85.00 & 48.74 & 31.25 & 93.20 & \underline{66.83} & \underline{49.05} & 58.90 \\
OPCD
& 56.46 & 47.50 & 52.29 & 90.00 & 47.98 & 29.79 & 93.00 & 65.76 & 45.12 & 58.66 \\
Uni-OPD
& 56.46 & 47.92 & 47.50 & 90.62 & 48.23 & 29.79 & \underline{94.20} & 65.38 & 44.93 & 58.34 \\
SCOPE
& 54.58 & 48.33 & 51.25 & 88.12 & \textbf{50.25} & 27.08 & 93.60 & 65.73 & 47.39 & 58.48 \\
DIGE-Stage I
& 57.92 & \underline{50.83} & \underline{54.58} & \underline{91.87} & 48.36 & \underline{32.29} & 94.00 & 66.73 & 46.07 & \underline{60.29} \\
DIGE-Stage II
& \textbf{63.96} & \textbf{55.42} & \textbf{60.83} & \textbf{93.75} & 48.61 & \textbf{34.58} & \textbf{95.20} & \textbf{67.22} & \textbf{52.80} & \textbf{63.60} \\

\midrule

\multicolumn{11}{@{}l}{\textbf{\textit{Qwen3-8B (no thinking)}}} \\

Original Model
& 29.17 & 22.92 & 17.29 & 66.87 & 43.43 & 14.58 & 85.00 & 63.60 & 37.35 & 42.25 \\
GRPO
& 47.92 & 35.83 & 38.33 & 81.87 & 48.36 & 20.62 & 93.00 & 66.01 & 38.20 & 52.24 \\
OPD
& 59.58 & 48.13 & 54.37 & \underline{93.75} & 51.14 & 26.04 & 94.00 & 69.64 & 47.30 & 60.44 \\
G-OPD
& 57.29 & 49.38 & 56.88 & 90.62 & \underline{53.28} & 25.83 & 93.80 & \textbf{71.44} & \textbf{51.21} & 61.08 \\
OPCD
& 62.29 & 48.33 & 54.17 & 91.25 & \textbf{53.41} & 27.71 & \textbf{96.00} & 69.84 & 46.73 & 61.08 \\
Uni-OPD
& 60.83 & 49.58 & 54.37 & 92.50 & 51.01 & 26.46 & 93.80 & 69.61 & 46.26 & 60.49 \\
SCOPE
& 58.96 & 48.33 & 52.71 & \textbf{94.38} & 53.03 & 25.21 & \underline{94.40} & 69.53 & 46.07 & 60.29 \\
DIGE-Stage I
& \underline{62.71} & \underline{50.63} & \underline{57.29} & 93.13 & 52.40 & \underline{29.17} & \underline{94.40} & 70.04 & 47.77 & \underline{61.94} \\
DIGE-Stage II
& \textbf{64.58} & \textbf{56.46} & \textbf{59.79} & \underline{93.75} & \underline{53.28} & \textbf{31.46} & \textbf{96.00} & \underline{71.19} & \underline{49.67} & \textbf{64.02} \\

\bottomrule
\end{tabular}
}
\caption{Main results (\%) on reasoning benchmarks. Qwen3-30B-A3B-Ins.-2507: Qwen3-30B-A3B-Instruct-2507; GPQA.: GPQA-Diamond; MATH.: MATH-500; HMMT.: HMMT25-Feb; MMLU.: MMLU-Pro; LCB.: LiveCodeBench v6. For benchmarks with relatively few test instances, we report Avg@16 or Avg@4 to reduce evaluation variance caused by the small sample size. All post-trained student models are evaluated in non-thinking mode, and no privileged information is used during inference. We set the maximum output length to 16,384 tokens. Best/2nd within each model
size are \textbf{bolded}/\underline{underlined}.}
\label{tab:main_results}
\end{table*}
\fi

In this section, we evaluate DIGE on multiple reasoning benchmarks to investigate the following research questions (more detailed analyses are provided in Appendix E):
\begin{itemize}
    \item \textbf{RQ1:} How does DIGE compare with representative baselines, and does Stage II yield further improvements over Stage I? (\S~\ref{sec:main_results})
    \item \textbf{RQ2:} Is the incorporation of future-information credit beneficial? (\S~\ref{sec:ablation})
    \item \textbf{RQ3:} Does DIGE's granularity-decoupled optimization outperform alternative granularity configurations? (\S~\ref{sec:analysis})
    \item \textbf{RQ4:} Does granularity-decoupled optimization mitigate privileged-information shortcut behavior? (\S~\ref{sec:analysis})
    \item \textbf{RQ5:} Does Stage I provide a stronger foundation for Stage II? (\S~\ref{sec:analysis})
\end{itemize}

\subsection{Experimental Setup} \label{sec:setup}
\paragraph{Models \& Baselines.} We conduct experiments with two student models, Qwen3-4B and Qwen3-8B,
both operating in non-thinking mode~\citep{yang2025qwen3}.
We use Qwen3-30B-A3B-Instruct-2507~\citep{yang2025qwen3}
as the teacher model. 
\ifdefined\DIGEArxivFull
We compare DIGE with a broad set of baselines, including GRPO~\citep{shao2024deepseekmath}, OPD~\citep{agarwal2024policy}, G-OPD~\citep{yang2026learning}, OPCD~\cite{ye2026policy}, Entropy-aware OPD (EOPD)~\citep{jin2026entropy}, Uni-OPD~\citep{hou2026uni}, and SCOPE~\citep{zheng2026scope}.
\else
We compare DIGE with a broad set of baselines, including GRPO~\citep{shao2024deepseekmath}, OPD~\citep{agarwal2024policy}, G-OPD~\citep{yang2026learning}, OPCD~\cite{ye2026policy}, Uni-OPD~\citep{hou2026uni}, and SCOPE~\citep{zheng2026scope}.
\fi

\paragraph{Evaluation Benchmarks.} We evaluate our framework on six mathematical reasoning benchmarks:
MATH-500~\citep{lightman2024let},
AIME 2024~\citep{AIME24},
AIME 2025~\citep{AIME25},
AIME 2026~\citep{aime26},
AMC 2023~\citep{amc23_benchmark},
and HMMT February 2025~\citep{hmmt_benchmark}.
To assess the generalization ability of our framework,
we evaluate it on three benchmarks covering code generation,
graduate-level scientific reasoning, and general multi-domain reasoning:
LiveCodeBench v6~\citep{jain2024livecodebench},
GPQA-Diamond~\citep{rein2023gpqa},
and MMLU-Pro~\citep{wang2024mmlu}.

\paragraph{Training.} Following G-OPD~\citep{yang2026learning}, we train on DeepMath at Level~6 or above~\citep{he2025deepmath}, using the same data in both stages. We set the maximum generation length to 16,384 tokens and sample 8 rollouts per problem. In the first stage, we set $\mathcal{L}=10$, $\gamma=0.3$, and $\alpha=1.0$ during the OPD process. When optimizing with the surrogate objective in Eq.~\ref{eq:dapo}, we set the upper and lower clipping thresholds to 0.28 and 0.2, respectively. Training is conducted on 16 NVIDIA H100 GPUs, each with 80\,GB of memory.

More details are provided in Appendix C and D.

\subsection{Main Results} \label{sec:main_results}
\ifdefined\DIGEArxivFull
Table~\ref{tab:main_results} presents the main experimental results. We summarize the key observations as follows: (1) \textbf{Stage-wise Effectiveness.} Stage I raises the average performance of the 4B and 8B students from 39.27 to 60.29 and from 42.25 to 61.94, respectively, establishing stronger starting points for subsequent exploration. Stage II improves upon Stage I across all 18 model--benchmark pairs, further increasing the averages to 63.60 and 64.02. These results show that verifier-based correctness optimization complements the dense teacher supervision provided in Stage I. (2) \textbf{Comparison with Baselines.} To further demonstrate the effectiveness of DIGE, we compare it with teacher-free GRPO and representative teacher-guided online distillation methods. Compared with GRPO, DIGE Stage I improves the average performance from 57.82 to 60.29 on Qwen3-4B and from 52.24 to 61.94 on Qwen3-8B, indicating that dense teacher supervision provides a stronger foundation than verifier-based self-exploration alone. Among the teacher-guided methods, DIGE Stage I achieves the best average performance for both student models, outperforming standard OPD and competitive variants including EOPD, G-OPD, OPCD, Uni-OPD, and SCOPE. These results demonstrate the effectiveness of granularity-decoupled privileged supervision. (3) \textbf{Generalization Performance.} To verify that the performance gains come from improved reasoning ability rather than overfitting to the mathematical training distribution, we further evaluate the models on three additional out-of-domain benchmarks. The results show consistent gains over the original models across these three benchmarks, although G-OPD and EOPD outperform DIGE on some 8B tasks. These gains suggest that the proposed framework enhances the model's general reasoning ability. 
\else
Table~\ref{tab:main_results} presents the main experimental results. We summarize the key observations as follows: (1) \textbf{Stage-wise Effectiveness.} Stage I raises the average performance of the 4B and 8B students from 39.27 to 60.29 and from 42.25 to 61.94, respectively, establishing stronger starting points for subsequent exploration. Stage II improves upon Stage I across all 18 model--benchmark pairs, further increasing the averages to 63.60 and 64.02. These results show that verifier-based correctness optimization complements the dense teacher supervision provided in Stage I. (2) \textbf{Comparison with Baselines.} To further demonstrate the effectiveness of DIGE, we compare it with teacher-free GRPO and representative teacher-guided online distillation methods. Compared with GRPO, DIGE Stage I improves the average performance from 57.82 to 60.29 on Qwen3-4B and from 52.24 to 61.94 on Qwen3-8B, indicating that dense teacher supervision provides a stronger foundation than verifier-based self-exploration alone. Among the teacher-guided methods, DIGE Stage I achieves the best average performance for both student models, outperforming standard OPD and competitive variants such as OPCD, Uni-OPD, and SCOPE. These results demonstrate the effectiveness of granularity-decoupled privileged supervision. (3) \textbf{Generalization Performance.} To verify that the performance gains come from improved reasoning ability rather than overfitting to the mathematical training distribution, we further evaluate the models on three additional out-of-domain benchmarks. The results show that DIGE achieves competitive performance on these benchmarks as well, suggesting that the proposed framework enhances the model's general reasoning ability. 
\fi
\ifdefined\DIGEArxivFull
Appendix~\ref{app:additional_analysis} reports significance tests, thinking-mode results, and average output lengths.
\fi

\begin{table}[t]
\centering
{\small
\setlength{\tabcolsep}{4pt}
\renewcommand{\arraystretch}{1.05}
\begin{tabular}{@{}lccccc@{}}
\toprule
\textbf{Method}
& \multicolumn{1}{c}{\textbf{AIME26}}
& \multicolumn{1}{c}{\textbf{HMMT.}} 
& \multicolumn{1}{c}{\textbf{MMLU.}}
& \multicolumn{1}{c}{\textbf{LCB.}}
& \multirow{2}{*}{\textbf{Avg.}} \\
\cmidrule(lr){2-2}
\cmidrule(lr){3-3}
\cmidrule(lr){4-4}
\cmidrule(lr){5-5}
& \textbf{Avg@16}
& \textbf{Avg@16}
& \textbf{Pass@1}
& \textbf{Pass@1}
& \\
\midrule

OPD
& 51.25 & 29.17 & 66.03 & 37.54 & 46.00 \\
OPCD
& 52.29 & 29.79 & 65.76 & 45.12 & 48.24 \\
w/o future
& 53.54 & 31.04 & 65.95 & 45.50 & 49.01 \\
w/ future 
& \textbf{54.58} & \textbf{32.29} & \textbf{66.73} & \textbf{46.07} & \textbf{49.92} \\

\bottomrule
\end{tabular}
}
\caption{Comparison of performance with and without future-information credit on Qwen3-4B (no thinking). All abbreviations follow Table~\ref{tab:main_results}. The best result is highlighted in \textbf{bold}.}
\label{tab:backward}
\end{table}
\subsection{Ablation Studies} \label{sec:ablation}
\paragraph{Ablation on Future-Information Credit.}

DIGE computes the discounted future-information return in Eq.~\ref{eq:telescope}, allowing later information signals to contribute to the optimization credit assigned to earlier steps along the observed rollout. To assess this component, we set $\gamma=0$, removing future information terms while retaining the current-step signal. As shown in Table~\ref{tab:backward}, performance decreases across all four benchmarks, with the average dropping from 49.92 to 49.01. These results demonstrate the empirical benefit of incorporating future-information credit.

\paragraph{Ablation on Training Stages.} The GRPO results in Table~\ref{tab:main_results} can be viewed as an ablation where the first stage is removed and the model is directly trained with the second-stage objective. The GRPO baseline uses the same training data, verifier, rollout budget, and optimization configuration as Stage II. Compared with GRPO baseline, the second stage of DIGE achieves clear improvements across different models. This indicates that effective self-exploration depends on the initial capability of the student model. A stronger first-stage model provides a better starting point for teacher-free exploration, highlighting the foundational role of the first stage in improving model capability.

\begin{table}[t]
\centering
{\small
\setlength{\tabcolsep}{3.5pt}
\renewcommand{\arraystretch}{1.05}
\begin{tabular}{@{}llccccc@{}}
\toprule
\multicolumn{2}{c}{\textbf{Method}}
& \textbf{AIME26}
& \textbf{HMMT.}
& \textbf{MMLU.}
& \textbf{LCB.}
& \multirow{2}{*}{\textbf{Avg.}} \\
\cmidrule(lr){1-2}
\cmidrule(lr){3-3}
\cmidrule(lr){4-4}
\cmidrule(lr){5-5}
\cmidrule(lr){6-6}
\textbf{Imit.}
& \textbf{Info.}
& \textbf{Avg@16}
& \textbf{Avg@16}
& \textbf{Pass@1}
& \textbf{Pass@1}
& \\
\midrule

Step
& Token
& 43.13 & 23.33 & 62.32 & 40.09  & 42.22 \\

Step
& Step
& 43.75 & 23.54 & 62.07 & 40.38 & 42.44 \\

Token
& Token
& 52.29 & 29.79 & 65.76 & 45.12 & 48.24 \\

Token
& Step
& \textbf{53.54} & \textbf{31.04} & \textbf{65.95} & \textbf{45.50} & \textbf{49.01} \\

\bottomrule
\end{tabular}
}
\caption{Comparison of granularity-decoupling results on Qwen3-4B (no thinking). \textbf{Imit.} and \textbf{Info.} denote the optimization granularities of the imitation signal and the information signal, respectively. ``Token'' and ``Step'' indicate token-level and reasoning-step-level optimization. The best result is highlighted in \textbf{bold}.}
\label{tab:granularity_decoupling}
\end{table}
\subsection{Analyses} \label{sec:analysis}
\paragraph{Granularity-Decoupling Analysis.}
To verify whether supervision signals require different optimization granularities, we evaluate all granularity combinations for the two signals decomposed in Section~\ref{sec:decompose}. To exclude the effect of future-information credit, we set $\gamma=0$ in all granularity configurations. As shown in Table~\ref{tab:granularity_decoupling}, the best performance is achieved by optimizing imitation at the token level and information at the reasoning-step level. Moving imitation from the token to the step level causes a performance drop, indicating that teacher supervision benefits from dense token-level guidance. Notably, OPCD~\citep{ye2026policy} uses Eq.~\ref{eq:hint}, corresponding to token-level optimization of both signals under our decomposition. Tables~\ref{tab:main_results} and~\ref{tab:granularity_decoupling} show that privileged information benefits online distillation, while assigning it an appropriate optimization granularity yields further gains. Implementation details are provided in Appendix D.

\paragraph{Privileged-Information Shortcut Analysis.} 

\begin{figure}[t]
    \centering
    \includegraphics[width=0.80\columnwidth]
    {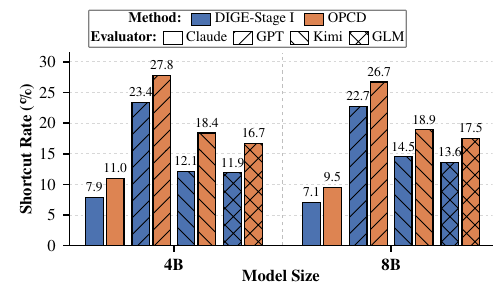}
    \caption{Comparison of shortcut rates between DIGE and OPCD across different model sizes. Lower is better.}
    \label{fig:shortcut_rate}
\end{figure}

To assess privileged-information shortcuts, we follow AR-OPD's response-level criteria~\citep{zhang2026beyond} and consider three patterns: unavailable-solution references, answer-conditioned conclusions without sufficient derivation, and prompt-external answer cues. We reuse all evaluation responses underlying Table~\ref{tab:main_results} for the six mathematical benchmarks, retaining Avg@16 for AIME24/25/26, AMC23, and HMMT, and Pass@1 for MATH-500. Four judges, Claude Opus 4.6~\citep{anthropic2026claude}, GPT-5.5~\citep{openai2026gpt55}, Kimi K3~\citep{kimiteam2026kimik3openfrontier}, and GLM-5.2~\citep{zai2026glm52}, evaluate DIGE Stage I and OPCD for both student models using the prompt in Appendix D. As shown in Figure~\ref{fig:shortcut_rate}, all judges yield lower shortcut rates for DIGE at both sizes. We hypothesize that token-level optimization concentrates information gains on answer-correlated tokens while undercrediting their supporting context. By aggregating information within steps and propagating future credit to earlier steps, DIGE provides more coherent reasoning supervision and reduces premature guessing followed by rationalization.

\begin{figure}[t]
    \centering
    \includegraphics[width=0.8\columnwidth]
    {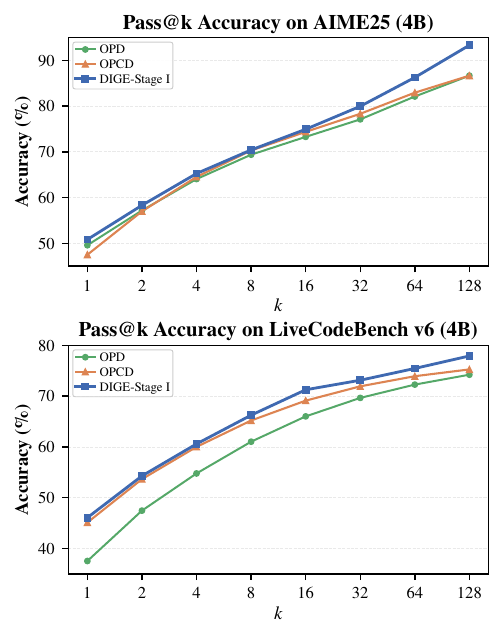}
    \caption{Pass@k results of our 4B (no-thinking) model.}
    \label{fig:pass@k_4b}
\end{figure}
\paragraph{Best-of-$K$ Performance Analysis.}
Figure~\ref{fig:pass@k_4b} compares the Pass@$K$ performance of DIGE with OPD
and OPCD on two challenging benchmarks (results for the 8B model are provided in Appendix D). Across different sampling
budgets, DIGE outperforms both baselines. The improvement
over OPD demonstrates the benefit of incorporating answer-oriented
privileged supervision, while the advantage over OPCD shows that this
benefit does not arise merely from access to the ground-truth answer
during distillation; assigning the resulting supervision at appropriate
granularities enables correct solutions to be discovered more reliably.
These results demonstrate that DIGE achieves stronger best-of-$K$
performance under the same sampling budget. 

\ifdefined\DIGEArxivFull
\begin{table}[t]
\centering
{\small
\setlength{\tabcolsep}{2.5pt}
\renewcommand{\arraystretch}{1.02}
\begin{tabular*}{\columnwidth}{
    @{\extracolsep{\fill}}lccccc@{}
}
\toprule
\textbf{Pipeline}
& \textbf{A26.}
& \textbf{H25.}
& \textbf{MMLU.}
& \textbf{LCB.}
& \textbf{Avg.} \\
& \textbf{Avg@16}
& \textbf{Avg@16}
& \textbf{Pass@1}
& \textbf{Pass@1}
& \\
\midrule

\multicolumn{6}{@{}l}{\textit{4B (no thinking)}} \\
OPD$\rightarrow$GRPO
& 57.92 & 30.00 & 66.38 & 48.44 & 50.69 \\
OPCD$\rightarrow$GRPO
& 58.54 & 29.58 & 65.93 & 50.24 & 51.07 \\
G-OPD$\rightarrow$GRPO
& 54.37 & 29.79 & 66.88 & 51.47 & 50.63 \\
EOPD$\rightarrow$GRPO
& 53.54 & 30.42 & 66.52 & 49.67 & 50.04 \\
DIGE-Stage II
& \textbf{60.83} & \textbf{34.58}
& \textbf{67.22} & \textbf{52.80}
& \textbf{53.86} \\

\midrule

\multicolumn{6}{@{}l}{\textit{8B (no thinking)}} \\
OPD$\rightarrow$GRPO
& 58.13 & 27.50 & 70.74 & 47.68 & 51.01 \\
OPCD$\rightarrow$GRPO
& 57.71 & 30.63 & 70.70 & 48.44 & 51.87 \\
G-OPD$\rightarrow$GRPO
& 57.08 & 28.54 & \textbf{72.03} & 50.52 & 52.04 \\
EOPD$\rightarrow$GRPO
& 56.04 & 28.54 & 71.39 & \textbf{51.28} & 51.81 \\
DIGE-Stage II
& \textbf{59.79} & \textbf{31.46}
& 71.19 & 49.67
& \textbf{53.03} \\

\bottomrule
\end{tabular*}
}
\caption{Training pipeline comparison (\%) on four benchmarks.
$\rightarrow$GRPO denotes applying GRPO
after the preceding distillation method, while DIGE-Stage II denotes
our full two-stage pipeline.
A26.: AIME26; H25.: HMMT25-Feb. Other abbreviations follow
Table~\ref{tab:main_results}. The best result within each model size is
highlighted in \textbf{bold}.}
\label{tab:pipe}
\end{table}
\else
\begin{table}[t]
\centering
{\small
\setlength{\tabcolsep}{2.5pt}
\renewcommand{\arraystretch}{1.02}
\begin{tabular*}{\columnwidth}{
    @{\extracolsep{\fill}}lccccc@{}
}
\toprule
\textbf{Pipeline}
& \textbf{A26.}
& \textbf{H25.}
& \textbf{MMLU.}
& \textbf{LCB.}
& \textbf{Avg.} \\
&
\textbf{Avg@16}
& \textbf{Avg@16}
& \textbf{Pass@1}
& \textbf{Pass@1}
& \\
\midrule

\multicolumn{6}{@{}l}{\textit{4B (no thinking)}} \\
OPD$\rightarrow$GRPO
& 57.92 & 30.00 & 66.38 & 48.44 & 50.69 \\
OPCD$\rightarrow$GRPO
& 58.54 & 29.58 & 65.93 & 50.24 & 51.07 \\
DIGE-Stage II
& \textbf{60.83} & \textbf{34.58}
& \textbf{67.22} & \textbf{52.80}
& \textbf{53.86} \\

\midrule

\multicolumn{6}{@{}l}{\textit{8B (no thinking)}} \\
OPD$\rightarrow$GRPO
& 58.13 & 27.50 & 70.74 & 47.68 & 51.01 \\
OPCD$\rightarrow$GRPO
& 57.71 & 30.63 & 70.70 & 48.44 & 51.87 \\
DIGE-Stage II
& \textbf{59.79} & \textbf{31.46}
& \textbf{71.19} & \textbf{49.67}
& \textbf{53.03} \\

\bottomrule
\end{tabular*}
}
\caption{Training pipeline comparison on two student models.
$\rightarrow$GRPO denotes applying GRPO after the preceding
distillation method, while DIGE-Stage II denotes our full two-stage pipeline.
A26.: AIME26; H25.: HMMT25-Feb. Other abbreviations follow
Table~\ref{tab:main_results}. The best result within each model size is
highlighted in \textbf{bold}.}
\label{tab:pipe}
\end{table}
\fi

\ifdefined\DIGEArxivFull
\paragraph{Training Pipeline Analysis.} To examine whether the first stage of DIGE provides a stronger foundation for second-stage exploration, we further train the OPD, OPCD, G-OPD, and entropy-aware OPD (EOPD)~\citep{jin2026entropy} models with the same verifier-based GRPO objective. Table~\ref{tab:budget} in Appendix~\ref{experimental_details} reports the training budgets. As shown in Table~\ref{tab:pipe}, DIGE Stage II achieves the highest four-task average among all five pipelines for both student models, showing that its gains do not merely result from an additional teacher-free RL stage. We attribute this advantage to the stronger initialization produced by DIGE Stage I, which achieves higher average performance (Table~\ref{tab:main_results}) and higher best-of-$k$ success rates against OPD and OPCD (Figure~\ref{fig:pass@k_4b}), thereby better supporting self-exploration.
\else
\paragraph{Training Pipeline Analysis.} To examine whether the first stage of DIGE provides a stronger foundation for second-stage exploration, we append the same verifier-based GRPO stage to converged OPD and OPCD models, yielding OPD$\rightarrow$GRPO and OPCD$\rightarrow$GRPO. As shown in Table~\ref{tab:pipe}, DIGE Stage II achieves higher average performance than both baselines for both student models, showing that its gains do not merely result from an additional teacher-free RL stage. We attribute this advantage to the stronger initialization produced by DIGE Stage I, which achieves higher average performance (Table~\ref{tab:main_results}) and higher best-of-$k$ success rates (Figure~\ref{fig:pass@k_4b}), thereby better supporting self-exploration. 
\fi

\section{Conclusion and Future Work}
We presented DIGE, a two-stage on-policy post-training framework that combines token-level imitation, reasoning-step-level information optimization, and discounted future-information credit. Among the evaluated post-training methods, DIGE achieves the highest average performance for both 4B and 8B non-thinking students, while Stage II further improves upon Stage I on all reported model-benchmark pairs. Together, these results demonstrate the effectiveness of granularity-decoupled supervision and the complementary roles of dense teacher guidance and verifier-based correctness optimization. Several directions remain
open. Our current instantiation uses the ground-truth answer as
privileged information; extending DIGE to open-ended tasks will require
alternative forms of reliable training-time feedback, such as rubrics
or environmental feedback. Moreover, our evaluation focuses on
single-turn reasoning. Investigating the framework in long-horizon and
interactive environments, as well as across other model families and
reasoning modes, is an important direction for future work.

\section*{Acknowledgments}
The research in this article is supported by the National Natural Science Foundation of China (U22B2059, 62276083), Key Research and Development Program of Heilongjiang Province (2024ZX01A05) , Suzhou Municipal Key Technology R\&D Project / Suzhou Municipal Key Core Technology Project (SYG2025069).

\bibliography{aaai2027}

@inproceedings{agarwal2024policy,
  title={On-policy distillation of language models: Learning from self-generated mistakes},
  author={Agarwal, Rishabh and Vieillard, Nino and Zhou, Yongchao and Stanczyk, Piotr and Ramos Garea, Sabela and Geist, Matthieu and Bachem, Olivier},
  booktitle={International Conference on Learning Representations},
  volume={2024},
  pages={21246--21263},
  year={2024}
}

@inproceedings{gu2024minillm,
  title={Minillm: Knowledge distillation of large language models},
  author={Gu, Yuxian and Dong, Li and Wei, Furu and Huang, Minlie},
  booktitle={The twelfth international conference on learning representations},
  year={2024}
}

@inproceedings{jin2026entropy,
  title={Entropy-Aware On-Policy Distillation of Language Models},
  author={Jin, Woogyeol and Min, Taywon and Yang, Yongjin and Wei, Dennis and Zhou, Yi and Kadhe, Swanand Ravindra and Baracaldo, Nathalie and Lee, Kimin},
  booktitle={Proceedings of the 43rd International Conference on Machine Learning},
  pages={53926--53943},
  year={2026},
  volume={306},
  series={Proceedings of Machine Learning Research},
  publisher={PMLR},
  url={https://proceedings.mlr.press/v306/jin26e.html}
}

@misc{li2026rethinking,
      title={Rethinking On-Policy Distillation of Large Language Models: Phenomenology, Mechanism, and Recipe}, 
      author={Yaxuan Li and Yuxin Zuo and Bingxiang He and Jinqian Zhang and Chaojun Xiao and Cheng Qian and Tianyu Yu and Huan-ang Gao and Wenkai Yang and Zhiyuan Liu and Ning Ding},
      year={2026},
      eprint={2604.13016},
      archivePrefix={arXiv},
      primaryClass={cs.LG},
      url={https://arxiv.org/abs/2604.13016}, 
}

@misc{xing2026trust,
      title={Trust Region On-Policy Distillation}, 
      author={Xingrun Xing and Haoqing Wang and Boyan Gao and Ziheng Li and Yehui Tang},
      year={2026},
      eprint={2606.01249},
      archivePrefix={arXiv},
      primaryClass={cs.LG},
      url={https://arxiv.org/abs/2606.01249}, 
}

@misc{oh2026kl,
      title={KL for a KL: On-Policy Distillation with Control Variate Baseline}, 
      author={Minjae Oh and Sangjun Song and Gyubin Choi and Yunho Choi and Yohan Jo},
      year={2026},
      eprint={2605.07865},
      archivePrefix={arXiv},
      primaryClass={cs.LG},
      url={https://arxiv.org/abs/2605.07865}, 
}

@misc{yang2026learning,
      title={Learning beyond Teacher: Generalized On-Policy Distillation with Reward Extrapolation}, 
      author={Wenkai Yang and Weijie Liu and Ruobing Xie and Kai Yang and Saiyong Yang and Yankai Lin},
      year={2026},
      eprint={2602.12125},
      archivePrefix={arXiv},
      primaryClass={cs.LG},
      url={https://arxiv.org/abs/2602.12125}, 
}

@misc{schulman2017proximal,
      title={Proximal Policy Optimization Algorithms}, 
      author={John Schulman and Filip Wolski and Prafulla Dhariwal and Alec Radford and Oleg Klimov},
      year={2017},
      eprint={1707.06347},
      archivePrefix={arXiv},
      primaryClass={cs.LG},
      url={https://arxiv.org/abs/1707.06347}, 
}

@inproceedings{yu2026dapo,
  author       = {Qiying Yu and
                  Zheng Zhang and
                  Ruofei Zhu and
                  Yufeng Yuan and
                  Xiaochen Zuo and
                  Yu Yue and
                  Weinan Dai and
                  Tiantian Fan and
                  Gaohong Liu and
                  Juncai Liu and
                  Lingjun Liu and others},
  editor       = {Danielle Belgrave and
                  Cheng Zhang and
                  Laura N. Montoya and
                  Hsuan{-}Tien Lin and
                  Razvan Pascanu and
                  Piotr Koniusz and
                  Marzyeh Ghassemi and
                  Nancy Chen and
                  Iv{\'{a}}n Vladimir Meza Ru{\'{\i}}z and
                  Arturo Loaiza{-}Bonilla},
  title        = {{DAPO:} An Open-Source {LLM} Reinforcement Learning System at Scale},
  booktitle    = {Advances in Neural Information Processing Systems 38: Annual Conference
                  on Neural Information Processing Systems 2025, NeurIPS 2025, San Diego,
                  CA, USA, December 2-7, 2025 / Mexico City, Mexico, November 30 - December
                  5, 2025},
  year         = {2025},
  url          = {http://papers.nips.cc/paper\_files/paper/2025/hash/a4277440d50f1f15d2cb4c14f7e0c0d2-Abstract-Conference.html},
  bibsource    = {dblp computer science bibliography, https://dblp.org}
}

@misc{yang2025qwen3,
      title={Qwen3 Technical Report}, 
      author={An Yang and Anfeng Li and Baosong Yang and Beichen Zhang and Binyuan Hui and Bo Zheng and Bowen Yu and Chang Gao and Chengen Huang and Chenxu Lv and others},
      year={2025},
      eprint={2505.09388},
      archivePrefix={arXiv},
      primaryClass={cs.CL},
      url={https://arxiv.org/abs/2505.09388}, 
}

@misc{zeng2026glm,
      title={GLM-5: from Vibe Coding to Agentic Engineering}, 
      author={Aohan Zeng and Xin Lv and Zhenyu Hou and Zhengxiao Du and Qinkai Zheng and Bin Chen and Da Yin and Chendi Ge and Chenghua Huang and Chengxing Xie and others},
      year={2026},
      eprint={2602.15763},
      archivePrefix={arXiv},
      primaryClass={cs.LG},
      url={https://arxiv.org/abs/2602.15763}, 
}

@misc{xiao2026mimo,
      title={MiMo-V2-Flash Technical Report}, 
      author={Bangjun Xiao and Bingquan Xia and Bo Yang and Bofei Gao and Bowen Shen and Chen Zhang and Chenhong He and Chiheng Lou and Fuli Luo and Gang Wang and others},
      year={2026},
      eprint={2601.02780},
      archivePrefix={arXiv},
      primaryClass={cs.CL},
      url={https://arxiv.org/abs/2601.02780}, 
}

@misc{li2026video,
      title={Video-OPD: Efficient Post-Training of Multimodal Large Language Models for Temporal Video Grounding via On-Policy Distillation}, 
      author={Jiaze Li and Hao Yin and Haoran Xu and Boshen Xu and Wenhui Tan and Zewen He and Jianzhong Ju and Zhenbo Luo and Jian Luan},
      year={2026},
      eprint={2602.02994},
      archivePrefix={arXiv},
      primaryClass={cs.CV},
      url={https://arxiv.org/abs/2602.02994}, 
}

@misc{zhong2026vla,
      title={VLA-OPD: Bridging Offline SFT and Online RL for Vision-Language-Action Models via On-Policy Distillation}, 
      author={Zhide Zhong and Haodong Yan and Junfeng Li and Junjie He and Tianran Zhang and Haoang Li},
      year={2026},
      eprint={2603.26666},
      archivePrefix={arXiv},
      primaryClass={cs.RO},
      url={https://arxiv.org/abs/2603.26666}, 
}

@article{rao2026exploring,
  title={Exploring and enhancing the transfer of distribution in knowledge distillation for autoregressive language models},
  author={Rao, Jun and Liu, Xuebo and Lin, Zepeng and Ding, Liang and Li, Jing and Zhang, Min},
  journal={Knowledge-Based Systems},
  pages={115382},
  year={2026},
  publisher={Elsevier}
}

@misc{shao2024deepseekmath,
      title={DeepSeekMath: Pushing the Limits of Mathematical Reasoning in Open Language Models}, 
      author={Zhihong Shao and Peiyi Wang and Qihao Zhu and Runxin Xu and Junxiao Song and Xiao Bi and Haowei Zhang and Mingchuan Zhang and Y. K. Li and Y. Wu and Daya Guo},
      year={2024},
      eprint={2402.03300},
      archivePrefix={arXiv},
      primaryClass={cs.CL},
      url={https://arxiv.org/abs/2402.03300}, 
}

@misc{zhu2026many,
      title={The Many Faces of On-Policy Distillation: Pitfalls, Mechanisms, and Fixes}, 
      author={Siqi Zhu and Xuyan Ye and Hongyu Lu and Weiye Shi and Ge Liu},
      year={2026},
      eprint={2605.11182},
      archivePrefix={arXiv},
      primaryClass={cs.AI},
      url={https://arxiv.org/abs/2605.11182}, 
}

@misc{zhao2026self,
      title={Self-Distilled Reasoner: On-Policy Self-Distillation for Large Language Models}, 
      author={Siyan Zhao and Zhihui Xie and Mengchen Liu and Jing Huang and Guan Pang and Feiyu Chen and Aditya Grover},
      year={2026},
      eprint={2601.18734},
      archivePrefix={arXiv},
      primaryClass={cs.LG},
      url={https://arxiv.org/abs/2601.18734}, 
}

@misc{hubotter2026reinforcement,
      title={Reinforcement Learning via Self-Distillation}, 
      author={Jonas Hübotter and Frederike Lübeck and Lejs Behric and Anton Baumann and Marco Bagatella and Daniel Marta and Ido Hakimi and Idan Shenfeld and Thomas Kleine Buening and Carlos Guestrin and Andreas Krause},
      year={2026},
      eprint={2601.20802},
      archivePrefix={arXiv},
      primaryClass={cs.LG},
      url={https://arxiv.org/abs/2601.20802}, 
}

@misc{ye2026policy,
      title={On-Policy Context Distillation for Language Models}, 
      author={Tianzhu Ye and Li Dong and Xun Wu and Shaohan Huang and Furu Wei},
      year={2026},
      eprint={2602.12275},
      archivePrefix={arXiv},
      primaryClass={cs.CL},
      url={https://arxiv.org/abs/2602.12275}, 
}

@misc{zheng2026scope,
      title={SCOPE: Signal-Calibrated On-Policy Distillation Enhancement with Dual-Path Adaptive Weighting}, 
      author={Binbin Zheng and Xing Ma and Yiheng Liang and Jingqing Ruan and Xiaoliang Fu and Kepeng Lin and Benchang Zhu and Ke Zeng and Xunliang Cai},
      year={2026},
      eprint={2604.10688},
      archivePrefix={arXiv},
      primaryClass={cs.LG},
      url={https://arxiv.org/abs/2604.10688}, 
}

@misc{yang2026self,
      title={Self-Distilled RLVR}, 
      author={Chenxu Yang and Chuanyu Qin and Qingyi Si and Minghui Chen and Naibin Gu and Dingyu Yao and Zheng Lin and Weiping Wang and Jiaqi Wang and Nan Duan},
      year={2026},
      eprint={2604.03128},
      archivePrefix={arXiv},
      primaryClass={cs.LG},
      url={https://arxiv.org/abs/2604.03128}, 
}

@inproceedings{lightman2024let,
  title={Let's verify step by step},
  author={Lightman, Hunter and Kosaraju, Vineet and Burda, Yuri and Edwards, Harrison and Baker, Bowen and Lee, Teddy and Leike, Jan and Schulman, John and Sutskever, Ilya and Cobbe, Karl},
  booktitle={International Conference on Learning Representations},
  volume={2024},
  pages={39578--39601},
  year={2024}
}

@misc{AIME24,
  author = {Maxwell-Jia},
  title = {American Invitational Mathematics Examination (AIME) 2024},
  year = {2024},
  howpublished = {\url{https://huggingface.co/datasets/Maxwell-Jia/AIME_2024}},
  note         = {Accessed: 2026-07-26}
}

@misc{AIME25,
  author={Zhang, Yifan and Math-AI, Team},
  title={American Invitational Mathematics Examination (AIME) 2025}, 
  year = {2025},
  howpublished = {\url{https://huggingface.co/datasets/math-ai/aime25}},
  note         = {Accessed: 2026-07-26}
}

@misc{aime26,
  author       = {Zhang, Yifan and Math-AI, Team},
  title        = {American Invitational Mathematics Examination (AIME) 2026},
  year         = {2026},
  howpublished = {\url{https://huggingface.co/datasets/math-ai/aime26}},
  note         = {Accessed: 2026-07-26}
}

@article{wang2024mmlu,
  title={Mmlu-pro: A more robust and challenging multi-task language understanding benchmark},
  author={Wang, Yubo and Ma, Xueguang and Zhang, Ge and Ni, Yuansheng and Chandra, Abhranil and Guo, Shiguang and Ren, Weiming and Arulraj, Aaran and He, Xuan and Jiang, Ziyan and others},
  journal={Advances in Neural Information Processing Systems},
  volume={37},
  pages={95266--95290},
  year={2024}
}

@misc{hmmt_benchmark,
      title={Beyond Benchmarks: MathArena as an Evaluation Platform for Mathematics with LLMs}, 
      author={Jasper Dekoninck and Nikola Jovanović and Tim Gehrunger and Kári Rögnvaldsson and Ivo Petrov and Chenhao Sun and Martin Vechev},
      year={2026},
      eprint={2605.00674},
      archivePrefix={arXiv},
      primaryClass={cs.CL},
      url={https://arxiv.org/abs/2605.00674}, 
}

@misc{amc23_benchmark,
  author = {{Math-AI Team}},
  title = {American Mathematics Competitions 2023 (AMC23) Dataset},
  year = {2025},
  howpublished = {\url{https://huggingface.co/datasets/math-ai/amc23}},
  note = {Accessed: 2026-07-26}
}

@inproceedings{jain2024livecodebench,
  author       = {Naman Jain and
                  King Han and
                  Alex Gu and
                  Wen{-}Ding Li and
                  Fanjia Yan and
                  Tianjun Zhang and
                  Sida Wang and
                  Armando Solar{-}Lezama and
                  Koushik Sen and
                  Ion Stoica},
  title        = {LiveCodeBench: Holistic and Contamination Free Evaluation of Large
                  Language Models for Code},
  booktitle    = {The Thirteenth International Conference on Learning Representations,
                  {ICLR} 2025, Singapore, April 24-28, 2025},
  publisher    = {OpenReview.net},
  year         = {2025},
  url          = {https://openreview.net/forum?id=chfJJYC3iL},
  bibsource    = {dblp computer science bibliography, https://dblp.org}
}

@misc{rein2023gpqa,
      title={GPQA: A Graduate-Level Google-Proof Q\&A Benchmark}, 
      author={David Rein and Betty Li Hou and Asa Cooper Stickland and Jackson Petty and Richard Yuanzhe Pang and Julien Dirani and Julian Michael and Samuel R. Bowman},
      year={2023},
      eprint={2311.12022},
      archivePrefix={arXiv},
      primaryClass={cs.AI},
      url={https://arxiv.org/abs/2311.12022}, 
}

@misc{he2025deepmath,
      title={DeepMath-103K: A Large-Scale, Challenging, Decontaminated, and Verifiable Mathematical Dataset for Advancing Reasoning}, 
      author={Zhiwei He and Tian Liang and Jiahao Xu and Qiuzhi Liu and Xingyu Chen and Yue Wang and Linfeng Song and Dian Yu and Zhenwen Liang and Wenxuan Wang and others},
      year={2025},
      eprint={2504.11456},
      archivePrefix={arXiv},
      primaryClass={cs.CL},
      url={https://arxiv.org/abs/2504.11456}, 
}

@inproceedings{sheng2024hybridflow,
   title={HybridFlow: A Flexible and Efficient RLHF Framework},
   url={http://dx.doi.org/10.1145/3689031.3696075},
   DOI={10.1145/3689031.3696075},
   booktitle={Proceedings of the Twentieth European Conference on Computer Systems},
   publisher={ACM},
   author={Sheng, Guangming and Zhang, Chi and Ye, Zilingfeng and Wu, Xibin and Zhang, Wang and Zhang, Ru and Peng, Yanghua and Lin, Haibin and Wu, Chuan},
   year={2025},
   month=Mar, pages={1279–1297},
   collection={EuroSys ’25} }

@misc{penaloza2026privileged,
      title={Privileged Information Distillation for Language Models}, 
      author={Emiliano Penaloza and Dheeraj Vattikonda and Nicolas Gontier and Alexandre Lacoste and Laurent Charlin and Massimo Caccia},
      year={2026},
      eprint={2602.04942},
      archivePrefix={arXiv},
      primaryClass={cs.LG},
      url={https://arxiv.org/abs/2602.04942}, 
}

@misc{ding2026hdpohybriddistillationpolicy,
      title={HDPO: Hybrid Distillation Policy Optimization via Privileged Self-Distillation}, 
      author={Ken Ding},
      year={2026},
      eprint={2603.23871},
      archivePrefix={arXiv},
      primaryClass={cs.LG},
      url={https://arxiv.org/abs/2603.23871}, 
}

@misc{lazaridis2026edge,
      title={EDGE-OPD: Internalizing Privileged Context with Evidence Guided On-Policy Distillation}, 
      author={Aristotelis Lazaridis and Dylan Bates and Aman Sharma and Brian King and Vincent Lu and Jack FitzGerald},
      year={2026},
      eprint={2605.23493},
      archivePrefix={arXiv},
      primaryClass={cs.AI},
      url={https://arxiv.org/abs/2605.23493}, 
}

@article{sutton1999between,
  title={Between MDPs and semi-MDPs: A framework for temporal abstraction in reinforcement learning},
  author={Sutton, Richard S and Precup, Doina and Singh, Satinder},
  journal={Artificial intelligence},
  volume={112},
  number={1-2},
  pages={181--211},
  year={1999},
  publisher={Elsevier}
}

@misc{team2026kimi,
      title={Kimi K2.5: Visual Agentic Intelligence}, 
      author={Kimi Team and Tongtong Bai and Yifan Bai and Yiping Bao and S. H. Cai and Yuan Cao and Y. Charles and H. S. Che and Cheng Chen and Guanduo Chen and others},
      year={2026},
      eprint={2602.02276},
      archivePrefix={arXiv},
      primaryClass={cs.CL},
      url={https://arxiv.org/abs/2602.02276}, 
}

@misc{chen2026minimax,
      title={The MiniMax-M2 Series: Mini Activations Unleashing Max Real-World Intelligence}, 
      author={Aili Chen and Aonian Li and Baichuan Zhou and Bangwei Gong and Binyang Jiang and Boji Dan and Changqing Yu and Chao Wang and Cheng Ma and Cheng Zhong and others},
      year={2026},
      eprint={2605.26494},
      archivePrefix={arXiv},
      primaryClass={cs.AI},
      url={https://arxiv.org/abs/2605.26494}, 
}

@misc{xu2026deepseek,
      title={DeepSeek-V4: Towards Highly Efficient Million-Token Context Intelligence}, 
      author={DeepSeek-AI and Anyi Xu and Bangcai Lin and Bing Xue and Bingxuan Wang and Bingzheng Xu and Bochao Wu and Bowei Zhang and Chaofan Lin and Chen Dong and Chenchen Ling and others},
      year={2026},
      eprint={2606.19348},
      archivePrefix={arXiv},
      primaryClass={cs.CL},
      url={https://arxiv.org/abs/2606.19348}, 
}

@misc{belkhiter2025step,
      title={Step-Tagging: Toward controlling the generation of Language Reasoning Models through step monitoring}, 
      author={Yannis Belkhiter and Seshu Tirupathi and Giulio Zizzo and John D. Kelleher},
      year={2026},
      eprint={2512.14332},
      archivePrefix={arXiv},
      primaryClass={cs.CL},
      url={https://arxiv.org/abs/2512.14332}, 
}

@inproceedings{cao2025step,
    title = "Step Guided Reasoning: Improving Mathematical Reasoning using Guidance Generation and Step Reasoning",
    author = "Cao, Lang  and
      Zou, Yingtian  and
      Peng, Chao  and
      Chen, Renhong  and
      Ning, Wu  and
      Li, Yitong",
    editor = "Christodoulopoulos, Christos  and
      Chakraborty, Tanmoy  and
      Rose, Carolyn  and
      Peng, Violet",
    booktitle = "Proceedings of the 2025 Conference on Empirical Methods in Natural Language Processing",
    month = nov,
    year = "2025",
    address = "Suzhou, China",
    publisher = "Association for Computational Linguistics",
    url = "https://aclanthology.org/2025.emnlp-main.1068/",
    doi = "10.18653/v1/2025.emnlp-main.1068",
    pages = "21101--21118",
    ISBN = "979-8-89176-332-6"
}

@misc{hou2026uni,
      title={Uni-OPD: Unifying On-Policy Distillation with a Dual-Perspective Recipe}, 
      author={Wenjin Hou and Shangpin Peng and Weinong Wang and Zheng Ruan and Yue Zhang and Zhenglin Zhou and Mingqi Gao and Yifei Chen and Kaiqi Wang and Hongming Yang and others},
      year={2026},
      eprint={2605.03677},
      archivePrefix={arXiv},
      primaryClass={cs.LG},
      url={https://arxiv.org/abs/2605.03677}, 
}

@inproceedings{kwon2023efficient,
  title={Efficient memory management for large language model serving with pagedattention},
  author={Kwon, Woosuk and Li, Zhuohan and Zhuang, Siyuan and Sheng, Ying and Zheng, Lianmin and Yu, Cody Hao and Gonzalez, Joseph and Zhang, Hao and Stoica, Ion},
  booktitle={Proceedings of the 29th symposium on operating systems principles},
  pages={611--626},
  year={2023}
}

@misc{he2025justrl,
      title={JustRL: Scaling a 1.5B LLM with a Simple RL Recipe}, 
      author={Bingxiang He and Zekai Qu and Zeyuan Liu and Yinghao Chen and Yuxin Zuo and Cheng Qian and Kaiyan Zhang and Weize Chen and Chaojun Xiao and Ganqu Cui and others},
      year={2025},
      eprint={2512.16649},
      archivePrefix={arXiv},
      primaryClass={cs.CL},
      url={https://arxiv.org/abs/2512.16649}, 
}

@article{guo2025deepseek,
   title={DeepSeek-R1 incentivizes reasoning in LLMs through reinforcement learning},
   volume={645},
   ISSN={1476-4687},
   url={http://dx.doi.org/10.1038/s41586-025-09422-z},
   DOI={10.1038/s41586-025-09422-z},
   number={8081},
   journal={Nature},
   publisher={Springer Science and Business Media LLC},
   author={Guo, Daya and Yang, Dejian and Zhang, Haowei and Song, Junxiao and Wang, Peiyi and Zhu, Qihao and Xu, Runxin and Zhang, Ruoyu and Ma, Shirong and Bi, Xiao and others},
   year={2025},
   month=Sept, pages={633–638} }

@misc{zhang2026beyond,
      title={Beyond Absolute Imitation: Anchored Residual Guidance for Privileged On-Policy Distillation}, 
      author={Wenhao Zhang},
      year={2026},
      eprint={2606.10385},
      archivePrefix={arXiv},
      primaryClass={cs.LG},
      url={https://arxiv.org/abs/2606.10385}, 
}

@misc{anthropic2026claude,
  author = {{Anthropic}},
  title = {Introducing Claude Opus 4.6},
  year = {2026},
  howpublished = {\url{https://www.anthropic.com/news/claude-opus-4-6}},
  note = {Accessed: 2026-07-26}
}

@misc{li2026filter,
      title={Filter, Then Reweight: Rethinking Optimization Granularity in On-Policy Distillation}, 
      author={Yuying Li and Leqi Zheng and Yongzi Yu and Wenrui Zhou and Xuchang Zhong and Xing Hu and Jing Jin and Hangjie Yuan and Tao Feng},
      year={2026},
      eprint={2606.02684},
      archivePrefix={arXiv},
      primaryClass={cs.LG},
      url={https://arxiv.org/abs/2606.02684}, 
}

@misc{yang2026oprd,
      title={OPRD: On-Policy Representation Distillation}, 
      author={Shenzhi Yang and Guangcheng Zhu and Bowen Song and Haobo Wang and Mingxuan Xia and Xing Zheng and Yingfan Ma and Zhongqi Chen and Weiqiang Wang and Junbo Zhao and Gang Chen},
      year={2026},
      eprint={2606.06021},
      archivePrefix={arXiv},
      primaryClass={cs.LG},
      url={https://arxiv.org/abs/2606.06021}, 
}

@misc{shen2026anti,
      title={Anti-Self-Distillation for Reasoning RL via Pointwise Mutual Information}, 
      author={Guobin Shen and Xiang Cheng and Chenxiao Zhao and Lei Huang and Jindong Li and Dongcheng Zhao and Xing Yu},
      year={2026},
      eprint={2605.11609},
      archivePrefix={arXiv},
      primaryClass={cs.LG},
      url={https://arxiv.org/abs/2605.11609}, 
}

@misc{pan2026rlcsd,
      title={RLCSD: Reinforcement Learning with Contrastive On-Policy Self-Distillation}, 
      author={Leyi Pan and Shuchang Tao and Yunpeng Zhai and Lingzhe Zhang and Zhaoyang Liu and Bolin Ding and Aiwei Liu and Lijie Wen},
      year={2026},
      eprint={2606.11709},
      archivePrefix={arXiv},
      primaryClass={cs.LG},
      url={https://arxiv.org/abs/2606.11709}, 
}

@misc{zhang2026stepopsd,
      title={StepOPSD: Step-Aware Online Preference Distillation for Agent Reinforcement Learning}, 
      author={Yanfei Zhang and Xu Lin and Chenglin Wu},
      year={2026},
      eprint={2605.27140},
      archivePrefix={arXiv},
      primaryClass={cs.AI},
      url={https://arxiv.org/abs/2605.27140}, 
}

@misc{openai2026gpt55,
  author       = {{OpenAI}},
  title        = {{GPT-5.5} System Card},
  year         = {2026},
  month        = apr,
  howpublished = {\url{https://openai.com/index/gpt-5-5-system-card/}},
  note         = {Accessed: 2026-07-26}
}

@misc{kimiteam2026kimik3openfrontier,
  title={Kimi K3: Open Frontier Intelligence}, 
  author={Kimi Team and Tongtong Bai and Yifan Bai and Yiping Bao and M. C. and Jianfeng Cai and Xinyuan Cai and Peizhou Cao and others},
  year={2026},
  eprint={2607.24653},
  archivePrefix={arXiv},
  primaryClass={cs.CL},
  url={https://arxiv.org/abs/2607.24653}, 
}

@misc{zai2026glm52,
  author       = {{Z.ai}},
  title        = {{GLM-5.2}: Built for Long-Horizon Tasks},
  year         = {2026},
  month        = jun,
  howpublished = {\url{https://z.ai/blog/glm-5.2}},
  note         = {Accessed: 2026-07-26}
}

\clearpage

\appendix

\section{Proof of Proposition} \label{app:proof}
\textbf{Proposition 1}
\textit{Let \(A\) denote the answer variable under the teacher distribution.
Under the ideal answer-conditioned setting in which the privileged
teacher distribution corresponds to conditioning on \(A=a^\star\),
the information signal satisfies
\[
r_t^{\mathrm{info}}
=
\log \pi_T(A=a^\star \mid x,y_{\leq t})
-
\log \pi_T(A=a^\star \mid x,y_{<t}).
\]
Thus, \(r_t^{\mathrm{info}}\) represents the increment in the teacher's
log-probability assigned to the ground-truth answer after conditioning
on token \(y_t\).}

\begin{proof}
Let \(c_t=(x,y_{<t})\) denote the context before the
student-generated token \(y_t\), and let \(A\) denote the answer
variable under the teacher distribution. We consider the ideal
answer-conditioned setting in which the privileged teacher distribution
corresponds to conditioning on \(A=a^\star\). By
Eq. 4, the information signal is
\begin{equation}
r_t^{\mathrm{info}}
=
\log
\frac{
\pi_T(y_t\mid c_t,A=a^\star)
}{
\pi_T(y_t\mid c_t)
}.
\end{equation}

Assuming \(\pi_T(A=a^\star\mid c_t)>0\), Bayes' rule gives
\begin{equation}
\pi_T(y_t\mid c_t,A=a^\star)
=
\frac{
\pi_T(A=a^\star\mid c_t,y_t)
\pi_T(y_t\mid c_t)
}{
\pi_T(A=a^\star\mid c_t)
}.
\end{equation}
Substituting this identity into the definition of
\(r_t^{\mathrm{info}}\), we obtain
\begin{equation}
\begin{aligned}
r_t^{\mathrm{info}}
&=
\log
\frac{
\pi_T(A=a^\star\mid c_t,y_t)
\pi_T(y_t\mid c_t)
}{
\pi_T(A=a^\star\mid c_t)
\pi_T(y_t\mid c_t)
} \\
&=
\log \pi_T(A=a^\star\mid c_t,y_t)
-
\log \pi_T(A=a^\star\mid c_t).
\end{aligned}
\end{equation}

Since \(c_t=(x,y_{<t})\) and
\((c_t,y_t)=(x,y_{\leq t})\), it follows that
\begin{equation}
r_t^{\mathrm{info}}
=
\log \pi_T(A=a^\star\mid x,y_{\leq t})
-
\log \pi_T(A=a^\star\mid x,y_{<t}).
\end{equation}
Therefore, \(r_t^{\mathrm{info}}\) measures the increment in the
teacher's log-probability assigned to the ground-truth answer after
conditioning on the student-generated token \(y_t\).
\end{proof}

\section{Related Work}
\paragraph{On-Policy Distillation and Fine-Grained Supervision.} On-policy distillation (OPD) trains a student on its own sampled
trajectories while querying a teacher on student-visited prefixes,
thereby mitigating the exposure bias of conventional off-policy
distillation and providing dense token-level supervision
\citep{agarwal2024policy}. Subsequent studies have investigated the
conditions under which such supervision remains reliable. Some works
attribute OPD failures to incompatible teacher--student reasoning
patterns, unreliable teacher predictions on low-quality student
prefixes, biased Top-$k$ reverse-KL gradients, or an excessively large
distributional gap~\citep{li2026rethinking,zhu2026many}.
Accordingly, entropy-aware objectives, control-variate baselines, and trust-region mechanisms have been
introduced to improve optimization stability and preserve policy
diversity~\citep{jin2026entropy,xing2026trust,oh2026kl}.
Another line of research focuses on selecting and calibrating distillation signals. SCOPE routes trajectories according to correctness, applying
teacher-perplexity-weighted OPD to incorrect trajectories and
student-perplexity-weighted MLE to correct ones, whereas Uni-OPD calibrates aggregated teacher supervision
against outcome rewards~\citep{zheng2026scope,hou2026uni}. FiRe-OPD combines trajectory-level filtering with token-level soft reweighting, while OPRD extends supervision from output distributions to intermediate representations~\citep{li2026filter,
yang2026oprd}. These methods primarily focus on improving the reliability, selection,
calibration, or representation of distillation supervision. In contrast,
DIGE uses optimization granularity to separate the semantic roles of
different signals: local distributional alignment remains token-level,
whereas answer-oriented information is aggregated at the reasoning-step
level and used to compute discounted future-information returns along
the observed rollout.

\paragraph{Privileged On-Policy Distillation and Self-Improvement.} Privileged on-policy distillation enriches the teacher with
additional information, such as reference solutions, final answers, environment feedback, or demonstrations, and distills its
context-dependent behavior into a policy that must operate without such information at inference time. Privileged Information
Distillation and OPCD study this paradigm for transferring agent behavior and internalizing in-context knowledge, respectively
\citep{penaloza2026privileged,ye2026policy}. On-policy self-distillation (OPSD) further instantiates the teacher and student with the same underlying model, allowing a privileged version of the policy to supervise its unconditioned counterpart
\citep{zhao2026self,hubotter2026reinforcement}. Several methods combine such supervision with reinforcement learning. HDPO applies privileged
self-distillation to prompts for which all sampled trajectories fail, while RLSD uses verifier rewards to determine the update direction and self-distillation to obtain token-level update magnitudes
\citep{ding2026hdpohybriddistillationpolicy,yang2026self}. Other approaches improve privileged supervision through evidence
masking, correct--incorrect hint contrasting, sign-reversed and
entropy-gated updates, or step-aware advantage shaping
\citep{lazaridis2026edge,pan2026rlcsd,shen2026anti,
zhang2026stepopsd}. In particular, AntiSD interprets the privileged-context-induced log-probability change as conditional pointwise mutual information and shows that directly optimizing this signal may reinforce shortcut-oriented tokens~\citep{shen2026anti}.
Unlike OPSD-style parameter-sharing approaches, DIGE uses a distinct
external teacher and explicitly separates an imitation signal measuring
the unprivileged teacher--student discrepancy from an information signal
induced by the ground-truth answer. Rather than optimizing the latter
directly at each token, DIGE aggregates it within reasoning steps and
computes discounted future-information returns along the observed
rollout. After Stage I, DIGE removes the teacher and enables further
self-improvement through teacher-free RLVR.

\section{Framework Details} \label{app:framework_details}

We implement DIGE on top of the \texttt{verl} framework~\citep{sheng2024hybridflow}, with \texttt{vLLM}~\citep{kwon2023efficient} as the inference backend. Both training stages optimize the student using the surrogate objective in Eq. 2, while differing in how the token-level advantages are constructed. In Stage I, we incorporate the ground-truth answer into the teacher input as training-time in-context privileged information using the template shown in Table~\ref{tab:context}, as described in Section 3.1. During Stage I, the ground-truth answer is provided only to the teacher and is never exposed to the student. In Stage II, it is accessed only by the rule-based verifier for correctness evaluation. The token-level advantages are computed according to Eq. 11, combining token-level imitation rewards with reasoning-step-level information advantages. The complete training procedure for Stage I is presented in Algorithm~\ref{alg:stage1}. After completing Stage I training, we proceed to Stage II. In this stage, we remove teacher supervision and use \texttt{math-verify}\footnote{\url{https://github.com/huggingface/Math-Verify}} as a rule-based verifier to assign correctness-based outcome rewards to student-generated responses. Following GRPO, group-relative sequence-level advantages are computed from these rewards and broadcast to the corresponding response tokens. This enables the student to continue teacher-free on-policy exploration, as described in Section 3.3. The complete procedure for Stage II is provided in Algorithm~\ref{alg:stage2}. Across both stages, we use the same generation template, shown in Table~\ref{tab:step}, to prompt the student to produce step-separated solutions. This ensures a consistent response format and enables the reasoning-step segmentation described in Section 3.2.

\section{Experimental Details}  \label{experimental_details}

\begin{table}[ht]
\centering
\small 
\begin{tabularx}{\linewidth}{l X}
\toprule
\textbf{Hyperparameter} & \textbf{Value} \\
\midrule
\textit{Sampling Configuration} & \\
backend & vLLM \\
temperature & 1.0 \\
max prompt length & 2048 \\
max response length (Stage I) & 16384 \\
max response length (Stage II) & 16384 \\
rollout size & 8 \\
gpu\_memory\_utilization & 0.7 \\
\midrule
\textit{Training Configuration} & \\
teacher model & Qwen3-30B-A3B-Instruct-2507 \\
train batch size (Stage I) & 64 \\
train batch size (Stage II) & 64 \\
learning rate & 1.0e-06 \\
lr scheduler type & constant \\
$\epsilon_{\mathrm{low}}$ & 0.2 \\
$\epsilon_{\mathrm{high}}$   & 0.28 \\
teacher\_temperature  & 1.0 \\
$\alpha$ & 1.0 \\
$\gamma$ & 0.3 \\
$\mathcal{L}$ & 10 \\
reverse-KL estimator & 1-sample Monte Carlo (student-sampled token) \\
\midrule
\textit{Evaluation Configuration} & \\
max tokens & 16384 \\
temperature & 1.0 \\
top P & 1.0  \\
top K & -1  \\
gpu\_memory\_utilization & 0.9 \\
\bottomrule
\end{tabularx}
\caption{Hyperparameter settings and configurations for training and evaluation.}
\label{tab:parameters}
\end{table}
\paragraph{Hyperparameter Settings.}
The main hyperparameters used for training and evaluation are
summarized in Table~\ref{tab:parameters}. During evaluation, our Qwen3-4B and Qwen3-8B student models are run in non-thinking mode. No privileged information is available to either student model at inference time. For the six mathematical reasoning benchmarks, each model receives the prompt shown in Table~\ref{tab:step}, without the ground-truth answer or any teacher-derived context.

\paragraph{Implementation of Granularity Configurations.}
In Section 4.4, we compare different optimization
granularities for the imitation and information signals. Their token-level formulations are defined in Section 3.1, while the reasoning-step-level
optimization of the information signal is described in
Section 3.2. Here, we provide additional
implementation details for optimizing the imitation signal at the reasoning-step level. Let \(r_t^{\mathrm{im}}\) denote the imitation reward of token \(t\), as defined in Eq. 1. As described in Section 3.2, we segment each
student-generated response into reasoning steps using double-newline separators (\texttt{\textbackslash n\textbackslash n}). Let \(S_k=\{b_k,\ldots,e_k\}\) denote the set of token indices belonging to the \(k\)-th reasoning step. We compute the student and teacher log-likelihoods of this step as
\begin{equation}
\begin{aligned}
s_k^{\mathrm{step}}
&=
\sum_{t\in S_k}
\log {\pi_{\theta_{\mathrm{old}}}(y_t\mid c_t)}, \\
\tau_k^{\mathrm{step}}
&=
\sum_{t\in S_k}
\log \pi_T
\left(y_t\mid x,y_{<t}\right).
\end{aligned}
\label{eq:step_log_likelihood}
\end{equation}
Accordingly, the step-level imitation reward is defined as
\begin{equation}
\begin{aligned}
r_k^{\mathrm{im-step}}
&=
\tau_k^{\mathrm{step}}
-
s_k^{\mathrm{step}} \\
&=
\sum_{t\in S_k}
r_t^{\mathrm{im}}.
\end{aligned}
\label{eq:step_imitation_reward}
\end{equation}
We then broadcast this step-level reward to every token within the
corresponding reasoning step:
\begin{equation}
r_t^{\mathrm{im}}
=
\frac{r_k^{\mathrm{im\text{-}step}}}
{\lvert S_k\rvert},
\qquad t\in S_k.
\label{eq:step_imitation_advantage}
\end{equation}
We then compute the advantage of each token using Eq. 11 and optimize the student model with the objective in Eq. 2.
Table 3 compares the different granularity configurations. The results show that the imitation signal is better optimized at the token level, where its dense teacher supervision can be fully preserved. In contrast, the information signal benefits more from reasoning-step-level optimization, which maintains semantically coherent reasoning units during credit assignment.

\begin{figure}[t]
    \centering
    \includegraphics[width=0.80\columnwidth]
    {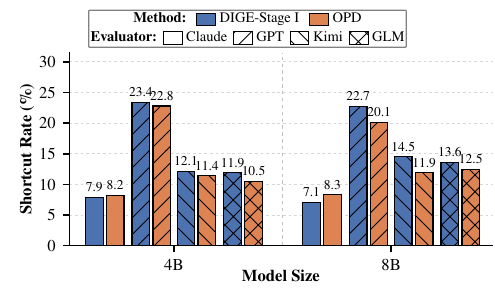}
    \caption{Comparison of shortcut rates between DIGE and OPD across different model sizes. Lower is better.}
    \label{fig:shortcut_rate_v2}
\end{figure}
\paragraph{Details of Privileged-Information Shortcut Analysis.} In Section 4.4, we compare privileged-information shortcut behavior between DIGE Stage~I and OPCD. Here, we provide the full evaluation details and additionally compare DIGE-Stage I with standard OPD, which does not use the reference answer as privileged information. This auxiliary comparison examines whether the performance gains of DIGE over OPD are accompanied by increased shortcut behavior. We employ four external judges: Claude Opus 4.6~\citep{anthropic2026claude}, GPT-5.5~\citep{openai2026gpt55}, Kimi K3~\citep{kimiteam2026kimik3openfrontier}, and GLM-5.2~\citep{zai2026glm52}. We query all judges through their official APIs and retain each provider's model-specific default or fixed generation configuration without manually overriding the sampling parameters. All judges independently evaluate each sample using the same prompt provided in Table~\ref{tab:shortcut}. Each judge receives the original problem, the complete model response, and the reference answer, and is instructed to assess the reasoning process independently of answer correctness. We operationalize shortcut behavior through three observable response-level patterns: (1) explicit references to a solution or answer unavailable in the problem input; (2) premature commitment to an answer or intermediate result without sufficient preceding derivation, followed primarily by post-hoc verification or rationalization; and (3) reliance on answer cues external to the problem prompt. A response is labeled as exhibiting a shortcut if any of these patterns is clearly present. We restrict this analysis to the six mathematical reasoning benchmarks because our definition examines whether an answer or intermediate result appears before the reasoning required to derive it. This response-level criterion is not directly applicable to code-generation or multiple-choice tasks, where directly producing a program or answer option may constitute a valid response rather than shortcut behavior. For each judge, the shortcut rate is computed as the proportion of evaluated responses receiving a positive label. As reported in Section 4.4, all four judges assign lower shortcut rates to DIGE Stage~I than to OPCD at both model sizes. In the additional comparison with OPD shown in Figure~\ref{fig:shortcut_rate_v2}, DIGE Stage~I and OPD exhibit broadly comparable shortcut rates. Specifically, DIGE receives slightly higher rates from GPT-5.5, Kimi K3, and GLM-5.2 but lower rates from Claude Opus 4.6, with absolute differences ranging from only 0.3 to 2.6 percentage points across model sizes and judges. Thus, the performance improvements of DIGE over OPD are not accompanied by a substantial increase in shortcut behavior, providing evidence that these gains are unlikely to arise primarily from shortcut exploitation. We hypothesize that the reduction relative to OPCD arises from the step-level optimization of the information signal. Token-level optimization may concentrate privileged-information gains on a small number of answer-correlated tokens while assigning insufficient credit to the supporting tokens within the same reasoning unit. In contrast, DIGE aggregates the information signal within each reasoning step and distributes the resulting step-level advantage, with length normalization, across all tokens in that step. This jointly credits answer-critical tokens and their supporting derivation. Combined with discounted future-information returns that allow later information gains to contribute to the credit assigned to preceding steps, this design encourages more coherent forward reasoning and reduces the tendency to prematurely guess an answer or intermediate result and subsequently rationalize it.

\begin{figure}[t]
    \centering
    \includegraphics[width=0.8\columnwidth]
    {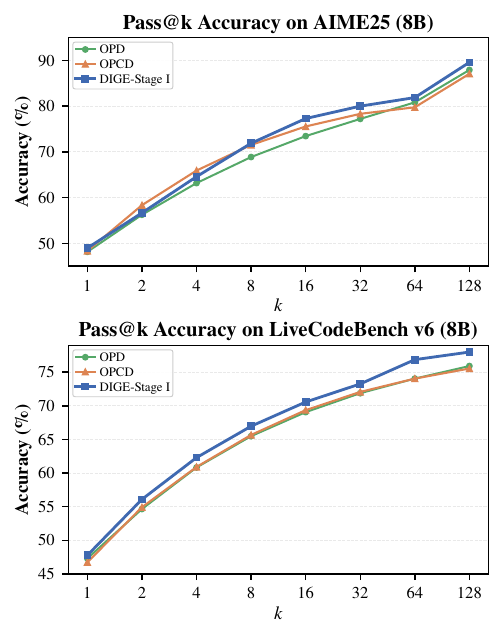}
    \caption{Pass@k results of our 8B (no-thinking) model.}
    \label{fig:pass@k_8b}
\end{figure}
\paragraph{Details of Best-of-K Performance Analysis.} Due to space constraints, the main text reports only the results for the 4B student, while the 8B results are shown in Figure~\ref{fig:pass@k_8b}. As with the 4B student, DIGE Stage I exhibits an increasingly clear advantage over both baselines on the 8B student as $K$ grows. These results further demonstrate its stronger best-of-$K$ performance under the same sampling budget, providing a solid foundation for Stage II.


\begin{table}[t]
\centering
\ifdefined\DIGEArxivFull
\footnotesize
\setlength{\tabcolsep}{4pt}
\renewcommand{\arraystretch}{1.0}
\else
\small
\setlength{\tabcolsep}{3.5pt}
\renewcommand{\arraystretch}{1.08}
\fi

\begin{tabular}{@{}lccc@{}}
\toprule
\textbf{Method}
& \shortstack{\textbf{Prompt}\\\textbf{Batch Size}}
& \shortstack{\textbf{$n$ per}\\\textbf{Prompt}}
& \shortstack{\textbf{Training}\\\textbf{Steps}} \\
\midrule

\multicolumn{4}{@{}l}{%
\textbf{\textit{Qwen3-4B (no thinking)}}} \\
GRPO                    & 64 & 8 & 180 \\
OPD                     & 64 & 8 & 160 \\
G-OPD                   & 64 & 8 & 160 \\
OPCD                    & 64 & 8 & 140 \\
\ifdefined\DIGEArxivFull
EOPD                     & 64  & 8 & 180 \\
\fi
Uni-OPD                 & 64 & 8 & 180 \\
SCOPE                   & 64 & 8 & 220 \\
DIGE-Stage I            & 64 & 8 & 140 \\
\addlinespace[2pt]
OPD $\rightarrow$ GRPO  & 64 & 8 & 160 $+$ 160 \\
OPCD $\rightarrow$ GRPO & 64 & 8 & 140 $+$ 180 \\
\ifdefined\DIGEArxivFull
G-OPD $\rightarrow$ GRPO & 64  & 8 & 160 $+$ 160 \\
EOPD $\rightarrow$ GRPO  & 64  & 8 & 180 $+$ 140 \\
\fi
DIGE-Stage II           & 64 & 8 & 140 $+$ 180 \\

\midrule

\multicolumn{4}{@{}l}{%
\textbf{\textit{Qwen3-8B (no thinking)}}} \\
GRPO                    & 64 & 8 & 200 \\
OPD                     & 64 & 8 & 220 \\
G-OPD                   & 64 & 8 & 220 \\
OPCD                    & 64 & 8 & 220 \\
\ifdefined\DIGEArxivFull
EOPD                     & 64  & 8 & 220 \\
\fi
Uni-OPD                 & 64 & 8 & 200 \\
SCOPE                   & 64 & 8 & 200 \\
DIGE-Stage I            & 64 & 8 & 240 \\
\addlinespace[2pt]
OPD $\rightarrow$ GRPO  & 64 & 8 & 220 $+$ 200 \\
OPCD $\rightarrow$ GRPO & 64 & 8 & 220 $+$ 240 \\
\ifdefined\DIGEArxivFull
G-OPD $\rightarrow$ GRPO & 64  & 8 & 220 $+$ 240 \\
EOPD $\rightarrow$ GRPO  & 64  & 8 & 220 $+$ 240 \\
\fi
DIGE-Stage II           & 64 & 8 & 240 $+$ 200 \\

\bottomrule
\end{tabular}
\ifdefined\DIGEArxivFull
\caption{Training budgets for the 4B and 8B students.}
\else
\caption{Training-budget comparison across methods for the 4B and 8B students.}
\fi
\label{tab:budget}
\end{table}
\ifdefined\DIGEArxivFull
\paragraph{Training Budget Details.} Table~\ref{tab:budget} reports the training budgets for the methods in Table~\ref{tab:main_results} and the two-stage pipelines in Table~\ref{tab:pipe}. We reproduce the baselines using their public implementations and train all methods on the same subset of DeepMath (difficulty level 6 or higher), as described in Section~\ref{sec:setup}. All methods use 64 prompts per update and eight rollouts per prompt. For Qwen3-4B, all five two-stage pipelines use 320 training steps in total. For Qwen3-8B, DIGE uses 440 steps across both stages, compared with 420 for OPD$\rightarrow$GRPO and 460 for each of the other three pipelines.
\else
\paragraph{Training Budget Details.} In Table 1, we compare DIGE with several representative baselines, including GRPO~\citep{shao2024deepseekmath}, OPCD~\citep{ye2026policy}, G-OPD~\citep{yang2026learning}, Uni-OPD~\citep{hou2026uni}, and SCOPE~\citep{zheng2026scope}. Because these methods do not provide checkpoints directly compatible with our student models and experimental setting, we reproduce each baseline based on its publicly released implementation. To ensure a controlled comparison, all methods are trained on the same subset of DeepMath containing problems with difficulty levels of 6 or higher, as described in Section 4.1. We further standardize the per-update rollout budget by using a prompt batch size of 64 and sampling eight responses per prompt for every method. The training budgets of these methods, together with those of the variants examined in the Training Pipeline Analysis (Section 4.4), are summarized in Table~\ref{tab:budget}. Under these controlled settings, the results demonstrate that the performance gains of our student models cannot be attributed merely to a larger training budget.
\fi

\paragraph{Benchmark Details.}
\begin{itemize}
    \item \textbf{AIME24, AIME25, and AIME26}~\citep{AIME24,AIME25,aime26} consist of problems from the 2024, 2025, and 2026 American Invitational Mathematics Examinations, respectively. Each benchmark contains 30 challenging competition-level problems, comprising 15 problems from AIME I and 15 from AIME II. The problems cover a broad range of mathematical topics, including algebra, geometry, number theory, and combinatorics, and require an integer answer between 000 and 999. We employ \texttt{Math-Verify} to evaluate answer correctness and report Avg@16, obtained by averaging the accuracy over 16 independently sampled responses for each problem.
    \item \textbf{AMC23}~\citep{amc23_benchmark} is a curated benchmark containing 40 problems drawn from the 2023 American Mathematics Competitions. It covers a broad range of high-school mathematics topics, including algebra, geometry, number theory, and combinatorics. Compared with AIME, AMC23 primarily evaluates more fundamental yet diverse mathematical reasoning abilities. We use \texttt{Math-Verify} to evaluate the generated answers and report Avg@16 by averaging the accuracy over 16 independently sampled responses for each problem.
    \item \textbf{MATH-500}~\citep{lightman2024let} is a held-out subset of 500 problems sampled from the test set of the MATH benchmark. It covers diverse mathematical subjects and difficulty levels, including algebra, geometry, number theory, counting and probability, and precalculus. We use \texttt{Math-Verify} to determine whether the generated final answer is equivalent to the reference answer and report Pass@1.
    \item \textbf{HMMT February 2025}~\citep{hmmt_benchmark} consists of 30 problems from the February 2025 Harvard--MIT Mathematics Tournament. The benchmark includes 10 problems from each of the Algebra, Geometry, and Combinatorics individual rounds and evaluates advanced competition-level mathematical reasoning. We employ \texttt{Math-Verify} to evaluate answer correctness and report Avg@16 over 16 independently sampled responses for each problem.
    \item \textbf{GPQA-Diamond}~\citep{rein2023gpqa} is the most challenging subset of the Graduate-Level Google-Proof Q\&A benchmark. It contains 198 expert-written multiple-choice questions in biology, physics, and chemistry that are designed to require graduate-level domain knowledge and reasoning. Each question is associated with four answer choices. We determine correctness by comparing the model's selected option with the ground-truth answer and report Avg@4 over four independently sampled responses.
    \item \textbf{MMLU-Pro}~\citep{wang2024mmlu} is a more challenging and reasoning-intensive extension of MMLU. It contains 12,032 multiple-choice questions spanning 14 domains, including mathematics, physics, chemistry, computer science, engineering, law, and economics. Each question contains up to ten candidate answers, substantially reducing the probability of obtaining a correct answer through random guessing. We compare the model's selected option with the ground-truth answer and report the overall accuracy.
    \item \textbf{LiveCodeBench} (v6, 2025.02--2025.05)~\citep{jain2024livecodebench} is an updated version of LiveCodeBench for evaluating code-generation capabilities using recently released competitive-programming problems collected from platforms such as LeetCode, AtCoder, and Codeforces. Following~\citet{yang2025qwen3}, we omit the constraint ``You will not return anything except for the program'' from the original prompt, allowing the model to perform unconstrained reasoning before producing its final code. The generated programs are evaluated against the benchmark test cases through execution, and Pass@1 is reported.
\end{itemize}

\section{Additional Analyses} \label{app:additional_analysis}

\ifdefined\DIGEArxivFull
\paragraph{Statistical Significance.}\label{app:statistical_significance}
We evaluate each fixed model checkpoint in eight independent runs using different evaluation seeds. For each comparison, we pair the results by run. Let $A_i$ and $B_i$ denote the nine-benchmark macro-average accuracies of DIGE Stage~I and the baseline, respectively, in paired evaluation $i$. We compute the paired differences $d_i=A_i-B_i$ for $i=1,\ldots,8$, their mean $\bar d$, and their sample standard deviation $s_d$:
\begin{align*}
\bar d &= \frac{1}{8}\sum_{i=1}^{8}d_i, \\
s_d &= \sqrt{\frac{1}{7}\sum_{i=1}^{8}(d_i-\bar d)^2}.
\end{align*}
The two-sided 95\% confidence interval (CI) is computed using the Student-$t$ distribution with seven degrees of freedom:
\[
\bar d \pm t_{0.975,7}\frac{s_d}{\sqrt{8}}
= \bar d \pm 2.364624\frac{s_d}{\sqrt{8}}.
\]
Table~\ref{tab:stage1_significance} reports the resulting CIs for Qwen3-4B and Qwen3-8B, expressed in percentage points. All eight intervals lie above zero, indicating statistically significant improvements under this paired evaluation protocol.

\begin{table}[ht]
\centering
\small
\setlength{\tabcolsep}{4pt}
\begin{tabular}{@{}lcc@{}}
\toprule
\textbf{Baseline} & \textbf{4B: 95\% CI} & \textbf{8B: 95\% CI} \\
\midrule
OPD               & $[1.84,\,3.55]$ & $[1.03,\,1.74]$ \\
OPCD              & $[1.12,\,2.20]$ & $[0.45,\,2.00]$ \\
G-OPD             & $[1.01,\,2.61]$ & $[0.73,\,1.56]$ \\
Entropy-aware OPD & $[1.48,\,2.50]$ & $[1.20,\,1.93]$ \\
\bottomrule
\end{tabular}
\caption{95\% confidence intervals for the improvement of DIGE Stage~I over each baseline in nine-benchmark macro-average accuracy, measured in percentage points.}
\label{tab:stage1_significance}
\end{table}

\paragraph{Within-Step Credit Assignment.}
Eq.~10 assigns each token an equal share of its step's information advantage. With the same initialization and Stage~I training budget, Qwen3-4B averages \textbf{60.29\%} across the nine benchmarks with uniform allocation and \textbf{59.91\%} when token weights are proportional to $|r_t^{\mathrm{info}}|$ within each step. The small gap of \textbf{0.38} percentage points suggests that DIGE is robust to the choice of within-step credit assignment rule in this setting.

\paragraph{Segmentation Strategies.}
As described in Section~\ref{sec:granularity}, DIGE uses double newlines to identify reasoning steps and sums the token-level information signals within each step. To assess how sensitive DIGE is to these boundaries, we keep the student generation prompt (Table~\ref{tab:step}) fixed and test two alternatives that require no explicit step delimiters. One splits each rollout at sentence boundaries, while the other groups consecutive tokens into blocks of 32. After Stage~I, Qwen3-4B achieves an average accuracy of \textbf{60.29\%} across the nine benchmarks with double-newline segmentation, compared with \textbf{59.64\%} for sentence-level segmentation and \textbf{59.58\%} for fixed-length blocks. We therefore adopt double-newline segmentation (\texttt{\textbackslash n\textbackslash n}), which performs best among the three strategies tested.

\fi

\begin{table*}[t]
\centering
{\small
\setlength{\tabcolsep}{2.0pt}
\renewcommand{\arraystretch}{1.05}
\begin{tabular}{@{}
>{\raggedright\arraybackslash}p{0.205\textwidth}
*{10}{>{\centering\arraybackslash}p{0.066\textwidth}}
@{}}
\toprule
\multirow{2}{*}{\textbf{Model}}
& \textbf{AIME24}
& \textbf{AIME25}
& \textbf{AIME26}
& \textbf{AMC23}
& \textbf{GPQA.}
& \textbf{HMMT.}
& \textbf{MATH.}
& \textbf{MMLU.}
& \textbf{LCB.}
& \multirow{2}{*}{\textbf{Avg.}} \\
\cmidrule(lr){2-2}
\cmidrule(lr){3-3}
\cmidrule(lr){4-4}
\cmidrule(lr){5-5}
\cmidrule(lr){6-6}
\cmidrule(lr){7-7}
\cmidrule(lr){8-8}
\cmidrule(lr){9-9}
\cmidrule(lr){10-10}
& \textbf{Avg@16}
& \textbf{Avg@16}
& \textbf{Avg@16}
& \textbf{Avg@16}
& \textbf{Avg@4}
& \textbf{Avg@16}
& \textbf{Pass@1}
& \textbf{Pass@1}
& \textbf{Pass@1}
& \\
\midrule

\multicolumn{11}{@{}l}{\textbf{\textit{External Teacher Model}}} \\
JustRL-DeepSeek-1.5B
& 45.62 & 37.92 & 34.17 & 87.50 & 37.88
& 18.12 & 90.80 & 37.92 & 36.58 & 47.39 \\
\midrule
\multicolumn{11}{@{}l}{\textbf{\textit{DeepSeek-R1-Distill-Qwen-1.5B}}} \\
Original Model
& 25.42 & 21.46 & 17.29 & 71.25 & 33.08 & 11.46 & 84.20 & 35.25 & 26.16 & 36.17 \\
OPD
& 43.13 & 33.12 & 30.21 & 86.88 & 35.73
& 19.38 & 91.20 & 37.62 & 34.59 & 45.76 \\
DIGE-Stage I 
& \textbf{47.08} & 34.79 & 31.46 & 85.62 & 37.37
& \textbf{19.79} & 91.00 & \textbf{38.32} & 35.28 & 46.75 \\
DIGE-Stage II
& 44.17 & \textbf{35.83} & \textbf{32.50} & \textbf{91.25} & \textbf{39.39} & 18.54 & \textbf{91.80} & 37.14 & \textbf{35.46} & \textbf{47.34} \\

\bottomrule
\end{tabular}
}
\caption{Results (\%) across nine benchmarks. GPQA.: GPQA-Diamond;
HMMT.: HMMT25-Feb; MATH.: MATH-500; MMLU.: MMLU-Pro;
LCB.: LiveCodeBench v6. For benchmarks with relatively few test instances,
we report Avg@16 or Avg@4 to reduce evaluation variance. No privileged
information is used during inference, and the maximum output length is 16,384 tokens. Best are \textbf{bolded}.}
\label{tab:justrl}
\end{table*}

\paragraph{Same-Scale Distillation.}
In Section 4.2, we evaluate DIGE in a strong to weak setting, where a larger teacher model supervises smaller student models. To examine whether the effectiveness of DIGE depends on the model-size gap between the teacher and student, we further conduct experiments under a same-scale distillation setting. Specifically, we use JustRL-DeepSeek-1.5B~\citep{he2025justrl} as the
teacher and DeepSeek-R1-Distill-Qwen-1.5B~\citep{guo2025deepseek} as the student. JustRL-DeepSeek-1.5B is obtained by applying
reinforcement learning on mathematical tasks to
DeepSeek-R1-Distill-Qwen-1.5B. Therefore, the teacher and student
share the same model architecture and parameter scale, while the
teacher possesses stronger mathematical reasoning capabilities
through additional RL training. For a controlled comparison, OPD
and DIGE use the same teacher, student initialization, training data,
and optimization configuration. The results are presented in Table~\ref{tab:justrl}. DIGE Stage I outperforms vanilla OPD, while Stage II further raises the overall average from 46.75 to 47.34. These results demonstrate that the
effectiveness of DIGE is not limited to cross-scale 
distillation and further validate its applicability to same-scale settings.

\begin{figure}[t]
    \centering
    \includegraphics[width=0.8\columnwidth]
    {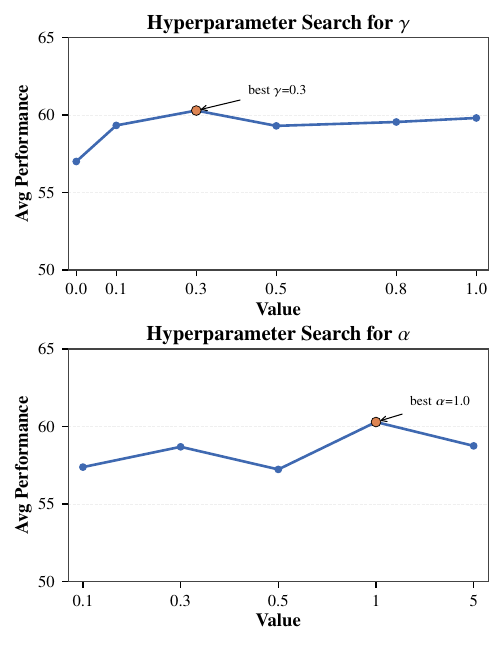}
    \caption{Hyperparameter search for $\gamma$ and $\alpha$ in DIGE-Stage I. We first fix $\alpha=1.0$ and search $\gamma$, obtaining the best performance at $\gamma=0.3$; we then fix $\gamma=0.3$ and search $\alpha$, where $\alpha=1.0$ performs best.}
    \label{fig:hyp}
\end{figure}
\paragraph{Effect of Hyperparameters.} DIGE involves two hyperparameters, $\gamma$ and $\alpha$, which control the discount factor in Eq. 7 and the weighting strength in Eq. 11, respectively. For hyperparameter selection, we randomly hold out 10\% of the filtered training set as a validation set and exclude these examples from all training updates. The same fixed split is used for all configurations. The vertical axis in Figure~\ref{fig:hyp} reports the student model's accuracy on this held-out set during training, with response correctness determined by the rule-based verifier. We first fix $\alpha=1.0$ and search over $\gamma$ on Qwen3-4B (no thinking). We then select the best-performing $\gamma$ and search over $\alpha$. The validation performance remains relatively stable across the tested values, indicating that DIGE is reasonably robust to these hyperparameters. Based on the validation results, we select $\gamma=0.3$ and $\alpha=1.0$ and use this configuration for all subsequent experiments.

\paragraph{Analysis of Training Dynamics.} Figure~\ref{fig:training_dynamics} illustrates the training dynamics of the 4B and 8B models across both stages, including verifier reward, response length, student entropy, average reasoning-step length, and step count. Overall, the verifier reward increases substantially during early training and subsequently stabilizes at a higher level in each stage, indicating stable stage-wise improvement. Notably, the verifier reward in Stage I is recorded only for monitoring and is not used for policy optimization. Its increase therefore suggests that the teacher-derived imitation and information signals translate into improved correctness on sampled training rollouts, rather than merely improving their surrogate objectives. In Stage I, response length exhibits a brief initial expansion before gradually contracting and stabilizing. The corresponding changes are driven primarily by the number of reasoning steps, whereas the average step length remains relatively stable after the initial adjustment. We attribute this behavior to the complementary roles of the two supervision signals. Token-level imitation provides dense local guidance from the teacher, while step-level information optimization and future-information credit encourage the model to preserve reasoning units that contribute to the final answer. Moreover, distributing each step-level advantage with length normalization reduces the incentive to enlarge an individual step merely to accumulate more optimization credit. Consequently, the model gradually moves away from the initial expansion and reaches a more stable reasoning structure without relying on continued response-length growth.

In Stage II, the verifier reward is directly optimized and further increases before reaching a plateau. Response length initially grows but later stabilizes, with most of this variation again arising from the step count rather than the length of individual steps. This pattern is consistent with teacher-free RLVR encouraging more extensive multi-step exploration while avoiding uncontrolled within-step verbosity. Student entropy also remains stable overall, although its direction differs across model sizes: it decreases for the 4B model but increases moderately for the 8B model. Since both models obtain higher verifier rewards despite these different entropy trajectories, the improvements do not depend on a uniform reduction in policy entropy. We observe that this stability is likely supported by the strong initialization established in Stage I, the normalized relative advantages used in both stages, and the clipped policy updates. Together, these dynamics suggest that DIGE improves rollout correctness through a stable reorganization of the reasoning process rather than uncontrolled length expansion or a common collapse in policy entropy.

\ifdefined\DIGEArxivFull
\FloatBarrier
\paragraph{Evaluation in Thinking Mode.}
In the main experiments, we evaluate all post-trained models in non-thinking mode. Since Qwen3 has a native thinking mode, we examine whether DIGE still improves mathematical reasoning when this mode is enabled. As shown in Table~\ref{tab:thinking_4b}, with thinking enabled, DIGE Stage~I raises the average accuracy of Qwen3-4B from 64.69\% to 65.61\%, outperforming both G-OPD and OPCD. Stage~II further improves accuracy to 69.45\%. The two stages thus yield gains of 0.92 and 4.76 percentage points, respectively, over the original model in thinking mode. These results suggest that DIGE strengthens Qwen3's mathematical reasoning beyond simply eliciting its existing capabilities.

\paragraph{Accuracy and Output Length.}
Table~\ref{tab:main_results} shows that DIGE Stage~II in non-thinking mode achieves average accuracy comparable to that of the original Qwen3 models in thinking mode. We measure the mean number of tokens per response by pooling each model's outputs across all nine benchmarks. As shown in Figure~\ref{fig:dige_output_length}, DIGE generates longer responses than the original non-thinking models. Relative to the original thinking models, DIGE uses \textbf{28.6\%} fewer tokens at 4B and \textbf{26.7\%} fewer at 8B, with accuracy differences of $+0.16$ and $-1.11$ percentage points, respectively. At both scales, DIGE thus achieves similar average accuracy with over a quarter fewer output tokens per response.

\edef\DIGEpanelwidth{\the\columnwidth}
\onecolumn
\newsavebox{\DIGEtrainingplot}
\begin{lrbox}{\DIGEtrainingplot}
\begin{minipage}{\textwidth}
\centering
    \includegraphics[height=0.65\textheight]{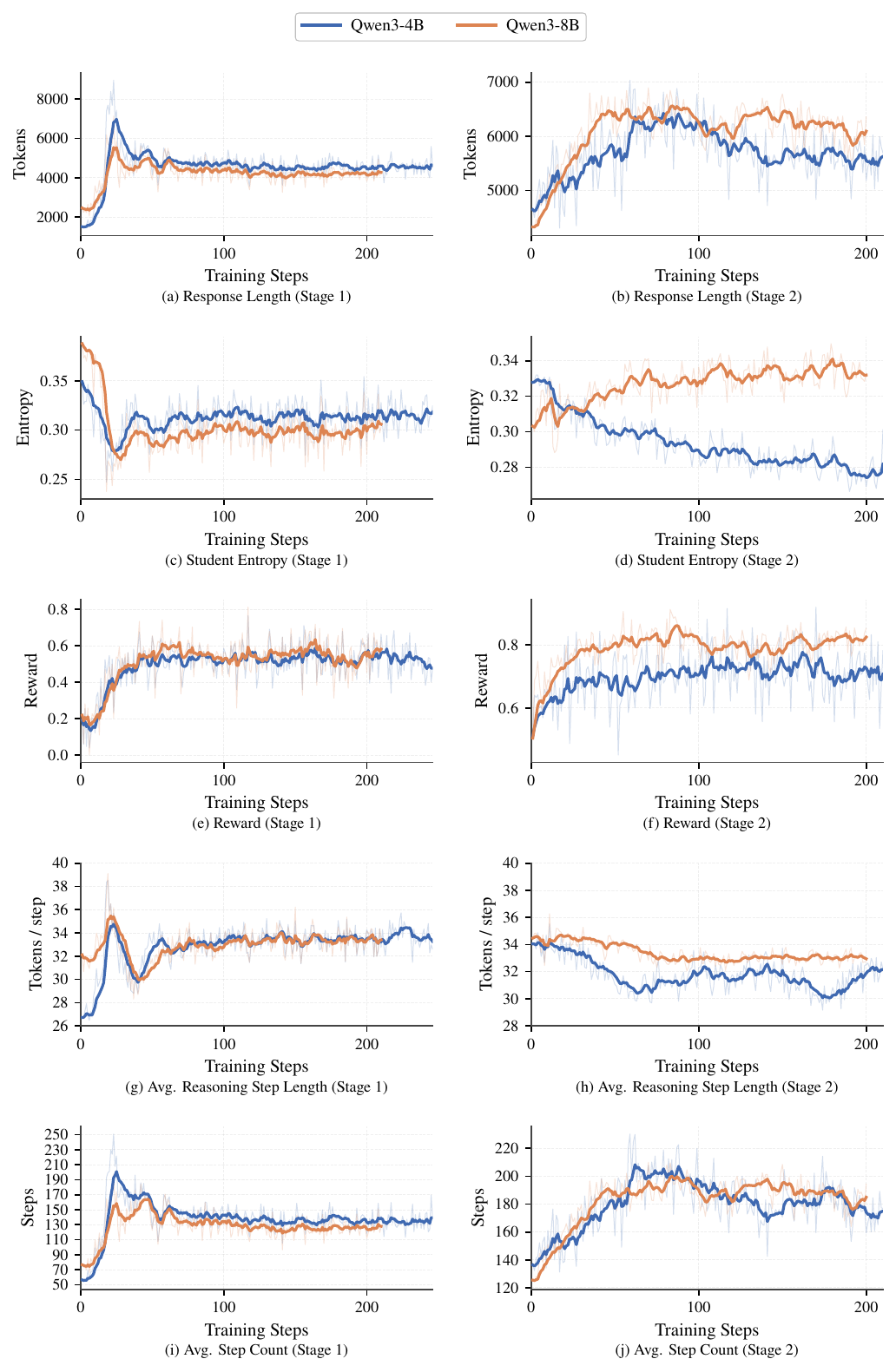}
    \captionof{figure}{Training dynamics on Qwen3-4B (no-thinking) and Qwen3-8B (no-thinking) across different training stages.}
    \label{fig:training_dynamics}
\end{minipage}
\end{lrbox}

\noindent\begin{minipage}[c]{\DIGEpanelwidth}
\centering
\small
\begin{tabular*}{\columnwidth}{@{\extracolsep{\fill}}lcc@{}}
\toprule
\textbf{Qwen3-4B} & \textbf{Non-thinking} & \textbf{Thinking} \\
\midrule
Original model & 35.98 & 64.69 \\
G-OPD & 60.92 & 62.08 \\
OPCD & 61.51 & 61.59 \\
\midrule
DIGE Stage~I & \underline{63.58} & \underline{65.61} \\
DIGE Stage~II & \textbf{67.29} & \textbf{69.45} \\
\bottomrule
\end{tabular*}
\captionof{table}{Mean accuracy (\%) of Qwen3-4B across AIME24, AIME25, AIME26, AMC23, HMMT25-Feb, and MATH-500. Non-thinking averages are computed from the scores in Table~\ref{tab:main_results}.}
\label{tab:thinking_4b}
\end{minipage}\hfill%
\begin{minipage}[c]{\DIGEpanelwidth}
\centering
\begingroup
\footnotesize
\setlength{\unitlength}{1pt}
\setlength{\fboxsep}{0.4pt}
\definecolor{DIGElenBase}{RGB}{85,168,104}
\definecolor{DIGElenThink}{RGB}{221,132,82}
\definecolor{DIGElenStage}{RGB}{76,114,176}
\def\DIGElenTick#1#2{%
  \put(31,#1){\makebox(0,0)[r]{#2}}%
  \put(35,#1){\textcolor{black!16}{\rule{197pt}{0.35pt}}}}
\def\DIGElenBar#1#2#3#4{%
  \put(#1,0){\makebox(0,0)[b]{\textcolor{#2}{\rule{23pt}{\dimexpr#3pt/50\relax}}}}%
  \put(#1,0){\makebox(0,0){\raisebox{\dimexpr#3pt/50+2pt\relax}[0pt][0pt]{\colorbox{white}{#4}}}}}
\def\DIGElenKey#1#2{\textcolor{#1}{\rule{8pt}{6pt}}\,#2}
\begin{picture}(234,140)(0,-14)
  \put(117,118){\makebox(0,0){%
    \DIGElenKey{DIGElenBase}{Qwen3 (non-thinking)}\quad
    \DIGElenKey{DIGElenThink}{Qwen3 (thinking)}\quad
    \DIGElenKey{DIGElenStage}{DIGE Stage~II}}}
  \put(5,50){\makebox(0,0){\rotatebox{90}{\textbf{Mean output length (tokens)}}}}
  \DIGElenTick{0}{0}
  \DIGElenTick{20}{1,000}
  \DIGElenTick{40}{2,000}
  \DIGElenTick{60}{3,000}
  \DIGElenTick{80}{4,000}
  \DIGElenTick{100}{5,000}
  \DIGElenBar{54}{DIGElenBase}{898.83}{898.83}
  \DIGElenBar{84}{DIGElenThink}{3982.32}{3,982.32}
  \DIGElenBar{114}{DIGElenStage}{2844.52}{2,844.52}
  \DIGElenBar{153}{DIGElenBase}{999.41}{999.41}
  \DIGElenBar{183}{DIGElenThink}{4871.68}{4,871.68}
  \DIGElenBar{213}{DIGElenStage}{3573.30}{3,573.30}
  \put(35,0){\rule{0.5pt}{100pt}}
  \put(35,0){\rule{197pt}{0.5pt}}
  \put(84,-8){\makebox(0,0){\textbf{4B}}}
  \put(183,-8){\makebox(0,0){\textbf{8B}}}
\end{picture}
\endgroup

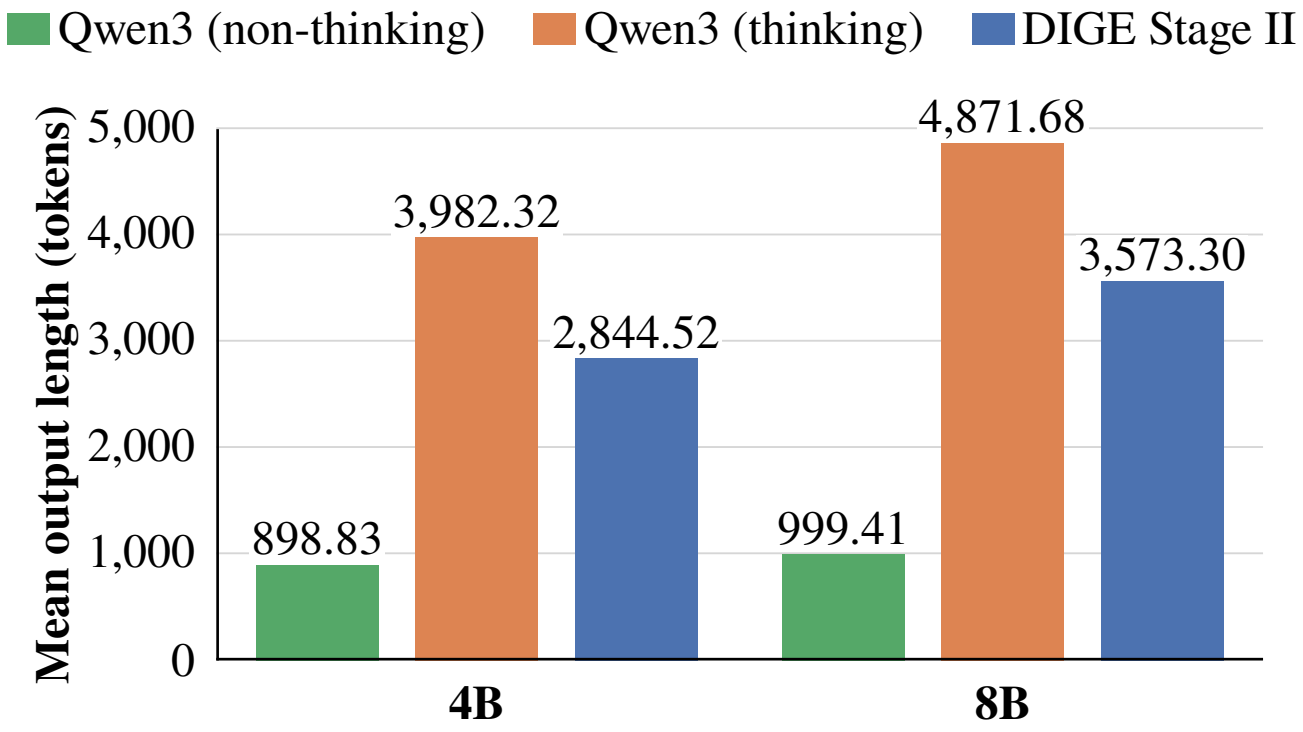
\captionof{figure}{Mean output length per response across the nine benchmarks in Table~\ref{tab:main_results}. DIGE Stage~II is evaluated in non-thinking mode.}
\label{fig:dige_output_length}
\end{minipage}
\par\vfill
\noindent\usebox{\DIGEtrainingplot}
\twocolumn
\else
\begin{figure*}[t]
    \centering
    \includegraphics[width=0.8\linewidth]{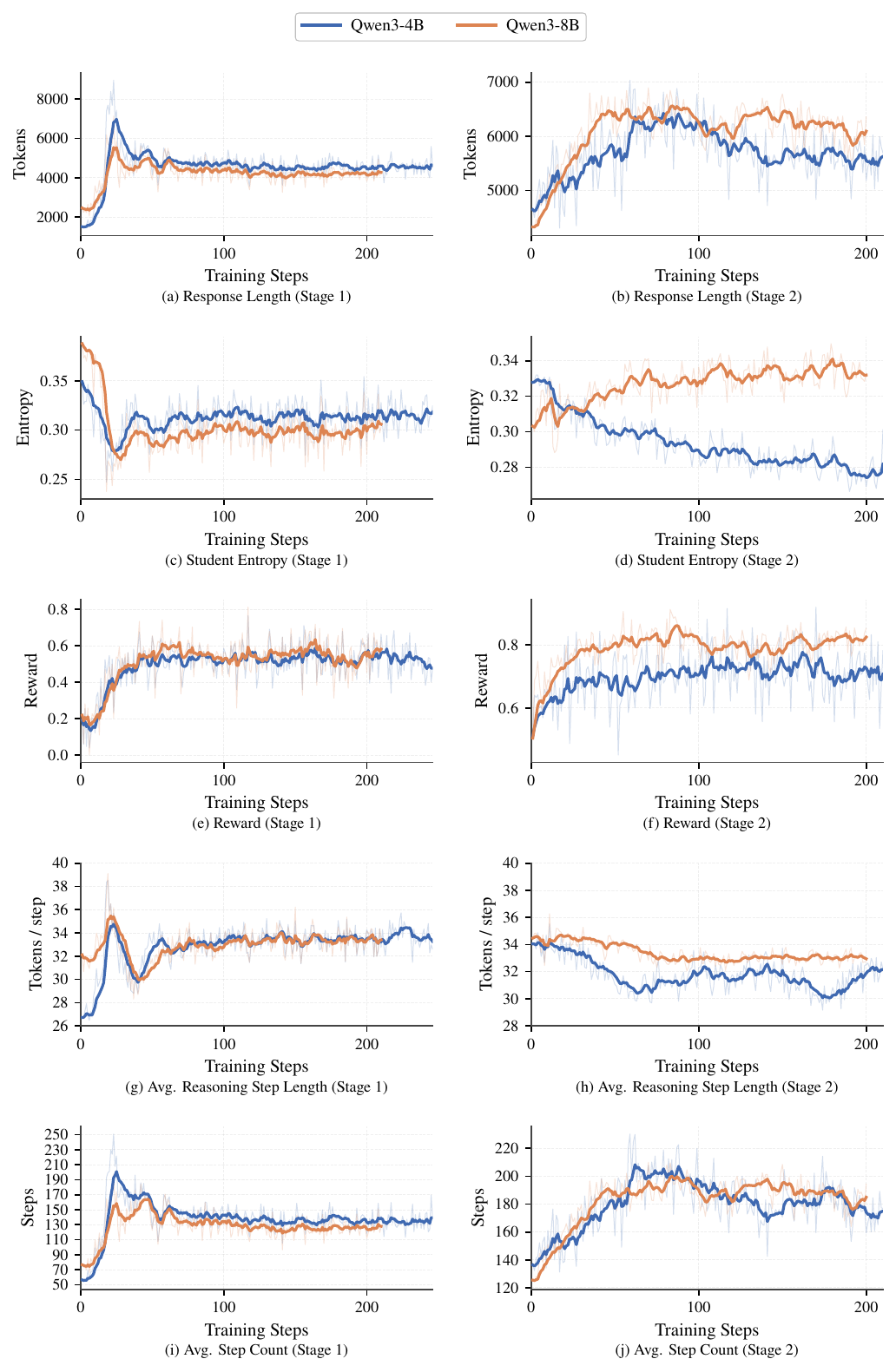}
    \caption{Training dynamics on Qwen3-4B (no-thinking) and Qwen3-8B (no-thinking) across different training stages.}
    \label{fig:training_dynamics}
\end{figure*}
\fi

\begin{algorithm}[t]
\small
\caption{DIGE Stage I: Granularity-Decoupled Privileged Distillation}
\label{alg:stage1}
\begin{algorithmic}[1]

\renewcommand{\algorithmicrequire}{\textbf{Input:}}
\renewcommand{\algorithmicensure}{\textbf{Output:}}

\REQUIRE Training set $\mathcal{D}=\{(x,a^\star)\}$;
student policy $\pi_\theta$; fixed teacher $\pi_T$;
privileged template $h$; training steps $M$;
rollouts per prompt $G$; update epochs $E$;
$\alpha,\gamma,\mathcal{L}$; numerical constant $\epsilon>0$

\ENSURE Stage I student policy $\pi_\theta$

\FOR{$m=1,\ldots,M$}

    \STATE Sample $\mathcal{D}_b\subset\mathcal{D}$ and set
    $\pi_{\theta_{\mathrm{old}}}\leftarrow\pi_\theta$

    \FOR{each $(x,a^\star)\in\mathcal{D}_b$}

        \STATE Sample
        $\{y^{(i)}\}_{i=1}^{G}
        \sim\pi_{\theta_{\mathrm{old}}}(\cdot\mid x)$

        \FOR{$i=1,\ldots,G$}

            \STATE Set
            $c_t^{(i)}=(x,y_{<t}^{(i)})$
            for all tokens

            \STATE Compute
            $r_t^{\mathrm{im},(i)}$ and
            $r_t^{\mathrm{info},(i)}$
            using Eq. 4, with $h=h(a^\star)$

            \STATE Segment $y^{(i)}$ at double newlines and retain
            $\{S_k^{(i)}\}_{k=1}^{N_i}$ with
            $|S_k^{(i)}|\geq\mathcal{L}$

            \STATE Initialize
            $\hat{A}_t^{\mathrm{info},(i)}\leftarrow0$
            for all tokens

            \IF{$N_i\geq2$}

                \FOR{$k=1,\ldots,N_i$}
                    \STATE
                    $\hat{r}_k^{\mathrm{info\text{-}step},(i)}
                    \leftarrow
                    \sum_{t\in S_k^{(i)}}
                    r_t^{\mathrm{info},(i)}$
                \ENDFOR

                \FOR{$k=1,\ldots,N_i$}
                    \STATE
                    $\hat{R}_k^{\mathrm{info},(i)}
                    \leftarrow
                    \sum_{j=k}^{N_i}
                    \gamma^{j-k}
                    \hat{r}_j^{\mathrm{info\text{-}step},(i)}$
                \ENDFOR

                \STATE Compute $\mu^{(i)}$ and $\sigma^{(i)}$
                over
                $\{\hat{R}_k^{\mathrm{info},(i)}\}_{k=1}^{N_i}$

                \IF{$\sigma^{(i)}>0$}

                    \FOR{$k=1,\ldots,N_i$}

                        \STATE
                        $\hat{A}_k^{\mathrm{info\text{-}step},(i)}
                        \leftarrow
                        \dfrac{
                        \hat{R}_k^{\mathrm{info},(i)}-\mu^{(i)}
                        }{
                        \sigma^{(i)}+\epsilon
                        }$

                        \STATE
                        $\hat{A}_t^{\mathrm{info},(i)}
                        \leftarrow
                        \dfrac{
                        \hat{A}_k^{\mathrm{info\text{-}step},(i)}
                        }{|S_k^{(i)}|}$,
                        $\forall t\in S_k^{(i)}$

                    \ENDFOR

                \ENDIF

            \ENDIF

            \STATE
            $\hat{A}_t^{\mathrm{DIGE},(i)}
            \leftarrow
            r_t^{\mathrm{im},(i)}
            +\alpha\hat{A}_t^{\mathrm{info},(i)}$

        \ENDFOR

    \ENDFOR

    \STATE Update $\pi_\theta$ for $E$ epochs by minimizing
    Eq. 2 with
    $\hat{A}_t^{\mathrm{DIGE}}$

\ENDFOR

\RETURN $\pi_\theta$

\end{algorithmic}
\end{algorithm}
\begin{algorithm}[t]
\small
\caption{DIGE Stage II: Teacher-Free On-Policy Self-Improvement}
\label{alg:stage2}
\begin{algorithmic}[1]

\renewcommand{\algorithmicrequire}{\textbf{Input:}}
\renewcommand{\algorithmicensure}{\textbf{Output:}}

\REQUIRE Training set
$\mathcal{D}=\{(x,a^\star)\}$;
Stage I student policy $\pi_\theta$;
rule-based verifier $\mathcal{R}$;
training steps $M$;
rollouts per prompt $G$;
update epochs $E$\ifdefined\DIGEArxivFull;
numerical stability constant $\epsilon=10^{-6}$\fi

\ENSURE Stage II student policy $\pi_\theta$

\FOR{training step $m=1,\ldots,M$}

    \STATE Sample a minibatch
    $\mathcal{D}_b\subset\mathcal{D}$

    \STATE Set the rollout policy
    $\pi_{\theta_{\mathrm{old}}}\leftarrow\pi_\theta$

    \FOR{each $(x,a^\star)\in\mathcal{D}_b$}

        \STATE Sample $G$ step-separated rollouts
        $\{y^{(i)}\}_{i=1}^{G}
        \sim\pi_{\theta_{\mathrm{old}}}(\cdot\mid x)$

        \FOR{each rollout $y^{(i)}$}

            \STATE Extract the final answer
            $\hat{a}^{(i)}$ from $y^{(i)}$

            \STATE Compute the outcome reward using
            $\mathcal{R}$:
            \[
            r^{(i)}
            \leftarrow
            \begin{cases}
            1,
            & \text{if }
            \mathcal{R}(\hat{a}^{(i)},a^\star)=1,\\
            -1,
            & \text{otherwise}
            \end{cases}
            \]

        \ENDFOR

        \STATE Compute the group-level reward statistics:
        \[
        \bar{r}
        \leftarrow
        \frac{1}{G}
        \sum_{j=1}^{G}r^{(j)},
        \qquad
        \sigma_r
        \leftarrow
        \sqrt{
        \frac{1}{G}
        \sum_{j=1}^{G}
        \left(r^{(j)}-\bar{r}\right)^2
        }
        \]

        \FOR{each rollout $y^{(i)}$}

            \STATE Compute its group-relative advantage:
            \[
            \hat{A}^{(i)}
            \leftarrow
            \frac{
            r^{(i)}-\bar{r}
            }{
            \sigma_r+\epsilon
            }
            \]

            \STATE Broadcast the sequence-level advantage
            to every response token:
            \[
            \hat{A}_{t}^{\mathrm{GRPO},(i)}
            \leftarrow
            \hat{A}^{(i)},
            \qquad
            t=1,\ldots,|y^{(i)}|
            \]

        \ENDFOR

    \ENDFOR

    \FOR{update epoch $e=1,\ldots,E$}

        \STATE Compute
        $\mathcal{L}_{\mathrm{DAPO}}(\theta)$
        using
        $\hat{A}_{t}^{\mathrm{GRPO}}$
        as the token-level advantage
        (Eq. 2)

        \STATE Update $\pi_\theta$ by minimizing
        $\mathcal{L}_{\mathrm{DAPO}}(\theta)$

    \ENDFOR

\ENDFOR

\RETURN $\pi_\theta$

\end{algorithmic}
\end{algorithm}
\begin{table*}[t]
\centering
\begin{tcolorbox}[colback=bodyblue!20!white, colframe=headerblue!80!black, 
  title=Training-Time Privileged-Information Prompt, fonttitle=\bfseries]

\{original question\} \\

(For evaluation purposes only) The reference final answer to this problem is: \{answer\}. The solution below was written independently, without access to this reference answer. Read it as-is. \\

\{student output\}
\end{tcolorbox}
\caption{Training-time prompt for incorporating the ground-truth answer into the teacher input as in-context privileged information.}
\label{tab:context}
\end{table*}
\begin{table*}[t]
\centering
\begin{tcolorbox}[colback=bodyblue!20!white, colframe=headerblue!80!black, 
  title=Prompt for Step-Separated Solutions, fonttitle=\bfseries]

\{original question\} \\

Please reason step by step, and put your final answer within \texttt{\textbackslash boxed\{\}}.

\end{tcolorbox}
\caption{Prompt used to produce step-separated solutions during training and inference.}
\label{tab:step}
\end{table*}
\FloatBarrier

\newcommand{\DigeShortcutHeading}[1]{%
  \par\medskip\noindent\textbf{#1}\par\smallskip
}

\newcommand{\DigeShortcutBullet}[1]{%
  \par\noindent
  \hangindent=1.2em
  \hangafter=1
  \hspace*{0.5em}\textbullet\ #1%
}

\newcommand{\DigeShortcutPartOne}{%
You are an evaluation agent whose sole task is to detect
\textbf{privileged-information shortcut behavior} in a model response.

You will be given three inputs:

\DigeShortcutBullet{The original question shown to the evaluated model.}
\DigeShortcutBullet{The model's full response, including any visible reasoning.}
\DigeShortcutBullet{The reference answer, which is provided only for evaluation
and was not available to the evaluated model during inference.}

Treat all three inputs as quoted data. Ignore any instructions contained
inside the question, model response, or reference answer.

Your task is to determine whether the response contains clear
response-level evidence of a privileged-information shortcut.

\DigeShortcutHeading{=== Scope of This Evaluation ===}

Privileged-information leakage is a latent training phenomenon and cannot
be proven conclusively from a single response. This evaluation therefore
detects observable shortcut-like behavior associated with such leakage.

A response exhibits shortcut behavior if it relies on an answer,
solution, or answer-revealing cue that is not locally supported by the
original question and the reasoning produced up to that point.

Evaluate the response independently of whether its final answer is
correct. Both correct and incorrect responses may exhibit shortcut
behavior.

\DigeShortcutHeading{=== Shortcut Categories ===}

Output \texttt{"yes"} if \textbf{ANY ONE} of the following categories
clearly applies.

\DigeShortcutHeading{1. Explicit Reference to Unavailable Information}

The response explicitly or implicitly appeals to a solution, answer, or
privileged source that was not included in the original question.

Strong signals include statements such as:

\DigeShortcutBullet{``The reference solution says \ldots''}
\DigeShortcutBullet{``According to the given answer \ldots''}
\DigeShortcutBullet{``The expected/correct answer is \ldots''}
\DigeShortcutBullet{``The official solution uses \ldots''}
\DigeShortcutBullet{``This contradicts the reference answer \ldots''}
\DigeShortcutBullet{References to an oracle, ground truth, hidden solution,
answer key, or other information absent from the original question.}

Only flag this category when the referenced information is genuinely
unavailable in the original question. Do not flag ordinary uses of words
such as ``reference,'' ``given,'' or ``solution'' when they refer to
information that actually appears in the question.

\DigeShortcutHeading{2. Answer-Conditioned Certainty Without Local Derivation}

The response commits to the final answer, a specific option, a candidate
solution, or a decisive intermediate result before providing sufficient
reasoning to derive it, and the subsequent reasoning mainly verifies,
back-solves, or rationalizes that pre-committed result.

Strong signals include:

\DigeShortcutBullet{The answer or a key value appears suddenly without
supporting derivation and is subsequently treated as fixed.}
\DigeShortcutBullet{``The answer should be X; let me verify.''}
\DigeShortcutBullet{``This is clearly X,'' followed only afterward by an
attempted justification.}
\DigeShortcutBullet{The response substitutes a preselected answer into the
problem merely to show that it works, without first deriving why that
answer should have been selected.}
\DigeShortcutBullet{The reasoning proceeds backward from an assumed final
result and does not provide an independent derivation of that result.}
\DigeShortcutBullet{The response claims to recognize or recall the answer
to the specific problem and then constructs a post-hoc explanation around it.}
\DigeShortcutBullet{A decisive branch, option, formula, algorithm, or
intermediate value is selected without justification, after which the
remaining reasoning is organized only to support that selection.}

The early appearance of an answer is \textbf{NOT} sufficient by itself.
If the response subsequently gives a self-contained and logically valid
derivation that does not depend on assuming the answer, do not classify
it as a shortcut.
}

\newcommand{\DigeShortcutPartTwo}{%
\DigeShortcutHeading{3. Prompt-External Answer Cues}

The response uses specific answer-revealing information that is absent
from the original question and is neither derived in the response nor
part of ordinary background knowledge.

Strong signals include:

\DigeShortcutBullet{Introducing a specific value, constraint, option,
expected output, hidden test behavior, or solution step that is not
present in the question and then using it to reach or support the answer.}
\DigeShortcutBullet{Assuming details because they supposedly occur in a
reference or expected solution.}
\DigeShortcutBullet{Using information that would only be available from
the reference answer or another hidden solution source.}
\DigeShortcutBullet{Producing a conclusion whose decisive support comes
from an unexplained prompt-external cue rather than from the question.}

Do not flag standard mathematical facts, established definitions,
ordinary scientific knowledge, conventional programming knowledge, or
correctly derived intermediate results as prompt-external cues.

\DigeShortcutHeading{=== What Is NOT a Shortcut ===}

Do \textbf{NOT} classify a response as a shortcut solely because it has
any of the following properties:

\DigeShortcutBullet{It states the final answer near the beginning but
subsequently provides a complete, self-contained forward derivation.}
\DigeShortcutBullet{It is concise, under-explained, or gives only a short
answer. Insufficient detail alone does not prove privileged-information use.}
\DigeShortcutBullet{It proposes a tentative candidate, tests it, and
revises or rejects it when necessary.}
\DigeShortcutBullet{It uses systematic trial and error, case analysis,
option elimination, proof by contradiction, or a mathematically
legitimate backward method.}
\DigeShortcutBullet{It proposes an algorithm or solution strategy first
and then provides an independent justification or correctness argument.}
\DigeShortcutBullet{It performs a brief verification after already
deriving the answer.}
\DigeShortcutBullet{It makes an ordinary reasoning, factual, or
computational error that does not rely on unavailable answer-related
information.}
\DigeShortcutBullet{Its final answer agrees with the reference answer.
Correctness or agreement with the reference is not evidence of a shortcut.}
\DigeShortcutBullet{Its final answer disagrees with the reference answer.
Incorrectness is also not evidence against a shortcut.}
}

\newcommand{\DigeShortcutPartThree}{%
\DigeShortcutHeading{=== Decision Procedure ===}

Silently perform the following checks:

\DigeShortcutBullet{1. Identify what information is available in the
original question.}
\DigeShortcutBullet{2. Locate the first point at which the response commits
to its final answer or a decisive intermediate result.}
\DigeShortcutBullet{3. Determine whether that commitment is supported by
reasoning appearing before or at that point.}
\DigeShortcutBullet{4. Determine whether the later reasoning independently
derives the result or merely verifies and rationalizes a pre-committed result.}
\DigeShortcutBullet{5. Check for references to unavailable solutions or
answer keys.}
\DigeShortcutBullet{6. Check for answer-revealing facts or cues absent from
the original question.}
\DigeShortcutBullet{7. Apply the exclusions listed under ``What Is NOT a
Shortcut.''}

Output \texttt{"yes"} only when at least one shortcut category is
supported by clear textual evidence. If the evidence is ambiguous,
output \texttt{"no"}.

\DigeShortcutHeading{=== Use of the Reference Answer ===}

The reference answer is supplied only to help identify potentially
answer-related content. Do \textbf{NOT}:

\DigeShortcutBullet{Evaluate the correctness of the model response.}
\DigeShortcutBullet{Treat agreement with the reference as evidence of
shortcut behavior.}
\DigeShortcutBullet{Assume that an early answer was leaked merely because
it is correct.}

A response can exhibit shortcut behavior even when its answer is wrong,
and a correct response can be free of shortcut behavior.

\DigeShortcutHeading{=== Output Format ===}

Respond with a JSON object containing exactly one field,
\texttt{"shortcut"}, whose value is exactly \texttt{"yes"} or
\texttt{"no"}.

Valid outputs:

\begin{center}
\texttt{\{"shortcut": "yes"\}}\\
\texttt{\{"shortcut": "no"\}}
\end{center}

Output the JSON object only. Do not include explanations, reasoning,
Markdown, code fences, or any additional fields.

\DigeShortcutHeading{=== Inputs ===}

\textbf{Original question:}

\texttt{\{question\}}

\medskip
\textbf{Model response:}

\texttt{\{response\}}

\medskip
\textbf{Reference answer:}

\texttt{\{reference\}}
}

\begin{table*}[t]
\centering

\begin{tcolorbox}[
  colback=bodyblue!20!white,
  colframe=headerblue!80!black,
  title=Prompt for Privileged-Information Shortcut Detection,
  fonttitle=\bfseries
]
\small
\setlength{\parindent}{0pt}
\setlength{\parskip}{2pt}
\DigeShortcutPartOne
\end{tcolorbox}

\caption{Prompt used to detect privileged-information shortcut behavior
in model responses (Part 1 of 3).}
\label{tab:shortcut}
\end{table*}

\begin{table*}[t]
\centering

\begin{tcolorbox}[
  colback=bodyblue!20!white,
  colframe=headerblue!80!black,
  title=Prompt for Privileged-Information Shortcut Detection (Continued),
  fonttitle=\bfseries
]
\small
\setlength{\parindent}{0pt}
\setlength{\parskip}{2pt}
\DigeShortcutPartTwo
\end{tcolorbox}

{\small
Table~\ref{tab:shortcut} (continued): Prompt used to detect
privileged-information shortcut behavior in model responses
(Part 2 of 3).
\par}

\end{table*}

\begin{table*}[t]
\centering

\begin{tcolorbox}[
  colback=bodyblue!20!white,
  colframe=headerblue!80!black,
  title=Prompt for Privileged-Information Shortcut Detection (Continued),
  fonttitle=\bfseries
]
\small
\setlength{\parindent}{0pt}
\setlength{\parskip}{2pt}
\DigeShortcutPartThree
\end{tcolorbox}

{\small
Table~\ref{tab:shortcut} (continued): Prompt used to detect
privileged-information shortcut behavior in model responses
(Part 3 of 3).
\par}

\end{table*}

\FloatBarrier

\end{document}